\documentclass[10pt,twocolumn,letterpaper]{article}

\usepackage[pagenumbers]{cvpr} %

\usepackage{adjustbox}   %
\usepackage{caption}     %

\usepackage{pifont}
\usepackage[nointegrals]{wasysym}
\newcommand{\cmark}{\textcolor{ForestGreen}{\ding{51}}}
\newcommand{\pmark}{\textcolor{BurntOrange}{\LEFTcircle}}
\newcommand{\xmark}{\textcolor{BrickRed}{\ding{55}}}
\usepackage{colortbl}
\usepackage{tikz}
\usetikzlibrary{arrows.meta,positioning,calc,shapes.geometric,shapes.arrows,decorations.text}
\usepackage{pgfplots}
\pgfplotsset{compat=1.18}
\definecolor{rvnavy}{RGB}{27,54,93}
\definecolor{rvteal}{RGB}{13,118,128}
\definecolor{rvnavybg}{RGB}{243,246,251}
\definecolor{rvtealbg}{RGB}{236,247,247}
\definecolor{rvborder}{RGB}{203,213,225}
\definecolor{rvtealborder}{RGB}{140,195,200}
\definecolor{rvtext}{RGB}{30,41,59}
\definecolor{rvmuted}{RGB}{100,116,139}
\definecolor{rvblue}{RGB}{235,243,253}
\definecolor{rvmint}{RGB}{231,246,240}
\definecolor{rvlilac}{RGB}{242,237,250}
\definecolor{rvcream}{RGB}{255,246,229}
\definecolor{rvviolet}{RGB}{97,76,134}
\definecolor{lawidentity}{RGB}{61,67,76}
\definecolor{lawidempotence}{RGB}{74,150,226}
\definecolor{lawinverse}{RGB}{23,147,111}
\definecolor{lawcomm}{RGB}{209,154,28}
\definecolor{lawnoncomm}{RGB}{194,65,47}
\definecolor{lawlww}{RGB}{91,63,176}
\newcommand{\lawmark}[1]{\textcolor{#1}{\rule{0.62em}{0.62em}}}
\tikzset{
  rvarrow/.style={-{Stealth[length=4.5pt,width=3.2pt]}, line width=0.7pt, draw=rvnavy},
  rvcard/.style={
    draw=rvborder, line width=0.6pt, rounded corners=2.5pt, fill=white,
    inner sep=6pt, font=\sffamily\fontsize{8.5}{10}\selectfont, text=rvtext
  },
  rvtitle/.style={font=\sffamily\fontsize{9}{11}\selectfont\bfseries, text=rvnavy}
}

\definecolor{cvprblue}{rgb}{0.21,0.49,0.74}
\usepackage[pagebackref,breaklinks,colorlinks,allcolors=cvprblue]{hyperref}

\def\confName{CVPR}
\def\confYear{2027}

\title{VideoGEAR: Do Video Generation and Editing Models Obey the Algebra of Their Instructions?}

\ifcsname lx@add@authors\endcsname
\author{Tafheem Ul Islam Malik$^{1}$$^{*}$ \quad
Iram Naseer$^{1}$$^{*}$ \quad
Tajamul Ashraf$^{1,2}$$^{\dagger}$ \quad
Janibul Bashir$^{1}$\\
$^{1}$Gaash Research Lab, National Institute of Technology Srinagar, India\\
$^{2}$Johns Hopkins University, USA}
\date{$^{*}$Equal contribution \quad $^{\dagger}$Corresponding author\\ Project page: \url{https://gaash-lab.github.io/VideoGEAR}}
\else
\author{Tafheem Ul Islam Malik$^{1*}$ \quad
Iram Naseer$^{1*}$ \quad
Tajamul Ashraf$^{1,2\dagger}$ \quad
Janibul Bashir$^{1}$\\[4pt]
{\normalsize $^{1}$Gaash Research Lab, National Institute of Technology Srinagar, India}\\
{\normalsize $^{2}$Johns Hopkins University, USA}\\[4pt]
{\small $^{*}$Equal contribution \quad $^{\dagger}$Corresponding author}\\
{\small Project page: \url{https://gaash-lab.github.io/VideoGEAR}}
}
\fi

\begin{document}
\twocolumn[{%
\renewcommand\twocolumn[1][]{#1}%
\maketitle
\begin{center}
  \captionsetup{type=figure}
  \includegraphics[width=\textwidth]{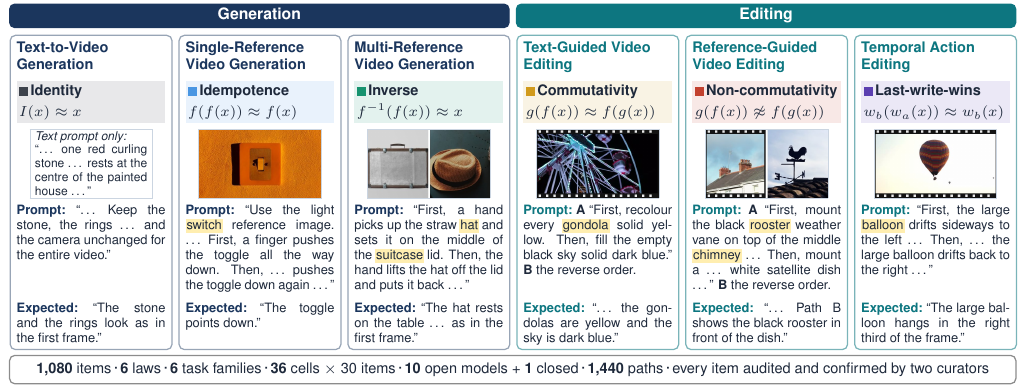}
  \captionof{figure}{\textbf{Overview of VideoGEAR across 6 task families and 6 algebraic laws.}
  Each card shows one item: its inputs (film border: source video; plain frame: reference image; highlighted words name them), its prompt, and the expected result. Commutativity and Non-commutativity items run as two independent calls, Path~A and Path~B, differing only in operation order, and their outputs are compared on the item's declared attributes; the other four laws use a single call with the full request. Tasks: text-to-video generation (T2V), single- and multi-reference video generation (SRVG, MRVG), text- and reference-guided video editing (TVE, RVE) and temporal action editing (TAE). Quotes are verbatim.}
  \label{fig:teaser}
\end{center}
\vspace{0.5em}
}]
\begin{abstract}
Video generation and editing models now take text, reference images, and source videos as input, yet benchmarks still judge each output in isolation. Many instructions instead define a relation: a no-op should change nothing, a repeated edit should add nothing, an undo should restore the start, and edits to different objects should commute. We introduce VideoGEAR, which tests six algebraic laws (Identity, Idempotence, Inverse, Commutativity, Non-commutativity, and Last-write-wins) across six task families, from text-to-video generation to temporal action editing. Its 1,080 human-curated items fill every task--law cell equally, and 360 pair two calls that differ only in operation order. A two-stage judge answers neutral per-video questions, and code applies the law; we validate it on controls with known verdicts and against blinded human ratings, where it outperforms a direct-question baseline (Cohen's $\kappa=0.65$ vs.\ 0.29). Across 10 open models and 27 model--task pairs, no model follows these instructions reliably: human raters pass 10.8\% of a weighted sample, and no law beyond Identity exceeds 6.4\%. Visual quality is high (0.713) while operation accuracy is low (0.252), and about 94\% of rated two-step paths fail first at the start or first step, before the law is tested. Editors often show the target state from the first frame without making the change. By the judge, the closed Gemini Omni 1.2 Flash does better but still fails most items, passing 44\% of a 72-item subset (95\% CI: 33--56\%). Code and data are released at \url{https://gaash-lab.github.io/VideoGEAR}.
\end{abstract}    
\begin{table*}[t]
\caption{Comparison with the closest benchmarks for each part of our design, under our task
  definitions (\cref{sec:task_law_definitions}): \cmark{} supported, \pmark{} partly,
  \xmark{} not supported. \pmark{} marks action edits without control of timing or order
  (IVEBench, VEFX-Bench, CoVEBench); single-call versus multi-call versions of the same
  edits, rather than matched orders (CoVEBench); several references per video without a
  multi-reference task (UniVBench); and image editing tested on the Inverse law only
  (Do-Undo).}
  \label{tab:related}
  \centering
  \setlength{\tabcolsep}{3pt}
  \resizebox{\textwidth}{!}{%
  \begin{tabular}{@{}lcccccccccc@{}}
    \toprule
    & \textbf{Ours} & RULER & TC-Bench & VBench-2.0 & OmniVBench & IVEBench & VEFX-Bench & CoVEBench & UniVBench & Do-Undo \\
    & & \cite{he2025rulerbench} & \cite{feng2024tcbench} & \cite{zheng2025vbench2} & \cite{li2026omnivbench}
      & \cite{chen2026ivebench} & \cite{gao2026vefxbench} & \cite{wu2026covebench} & \cite{wei2026univbench} & \cite{mahajan2025doundo} \\
    \midrule
    \multicolumn{11}{@{}l}{\textit{Task families}} \\
    Text-to-video generation   & \cmark & \cmark & \cmark & \cmark & \xmark & \xmark & \xmark & \xmark & \cmark & \xmark \\
    Single-reference generation & \cmark & \xmark & \xmark & \xmark & \cmark & \xmark & \xmark & \xmark & \cmark & \xmark \\
    Multi-reference generation & \cmark & \xmark & \xmark & \xmark & \cmark & \xmark & \xmark & \xmark & \pmark & \xmark \\
    Text-guided editing        & \cmark & \xmark & \xmark & \xmark & \xmark & \cmark & \cmark & \cmark & \cmark & \pmark \\
    Reference-guided editing   & \cmark & \xmark & \xmark & \xmark & \xmark & \xmark & \xmark & \xmark & \cmark & \xmark \\
    Temporal action editing    & \cmark & \xmark & \xmark & \xmark & \xmark & \pmark & \pmark & \pmark & \xmark & \xmark \\
    \midrule
    \multicolumn{11}{@{}l}{\textit{Protocol}} \\
    Operation laws tested      & \cmark & \xmark & \xmark & \xmark & \xmark & \xmark & \xmark & \xmark & \xmark & \pmark \\
    Matched A/B paths          & \cmark & \xmark & \xmark & \xmark & \xmark & \xmark & \xmark & \pmark & \xmark & \xmark \\
    \bottomrule
  \end{tabular}%
  }
\end{table*}

\section{Introduction}

\label{sec:intro}

Video models now take text, reference images and source videos as input: one model, such as
VACE~\cite{jiang2025vace} or EditVerse~\cite{ju2026editverse}, can generate from a prompt, keep
the identity of several reference subjects and edit an existing video by instruction.
Benchmarks have grown with them. Multi-dimensional suites~\cite{huang2024vbench,huang2025vbenchpp,han2025videobench},
compositional and narrative tests~\cite{sun2025t2vcompbench,wang2025storyeval}, physics
benchmarks~\cite{bansal2025videophy,meng2025phygenbench,bansal2026videophy2,gu2026phyworldbench,tragoudaras2026morpheus,guo2025t2vphysbench}
and editing benchmarks~\cite{li2025fivebench,sun2025vebench,chen2025editboard,chen2026ivebench}
score quality, prompt alignment, physical plausibility and fidelity to the source.
\cref{tab:related} compares our design with the closest of them.

Almost all of this work scores an output in isolation, against its prompt, source,
reference, or a learned preference model~\cite{wang2025aigvassessor,tong2025mjvideo,liu2025videoreward,wang2026love}.
This misses failures that matter in practice. A no-op request should leave the video
untouched; a filter applied twice should change nothing more; adding then removing a hat
should restore the original. Edits to different objects should commute, but edits to the
same object (painting a wall, hanging a picture on it) should not. Of two conflicting
instructions, the later should win. Each expectation relates an output to its input, two
states of one video, or two outputs from the same start. Two videos can be equally sharp
and prompt-aligned while only one satisfies such a relation. We call preserving these
relations \emph{relational instruction following}.

The expectations are six algebraic laws of operations: Identity, Idempotence, Inverse,
Commutativity, Non-commutativity, and Last-write-wins (LWW). Software that edits shared
state, such as undo systems and conflict-free replicated data types~\cite{shapiro2011crdt},
is built on these laws and enforces them across separate calls. We test them within a
single call whose instruction states the whole sequence, as when a user requests several
changes at once; chained calls are tested on a subset (\cref{sec:results_ablations}). To
our knowledge, no video benchmark tests all six laws across generation and editing
(\cref{sec:related}).

We introduce VideoGEAR (Video Generation and Editing Algebraic Rules), a benchmark that crosses six task families with the six laws: text-to-video generation (T2V), single- and
multi-reference video generation (SRVG, MRVG), and text-guided, reference-guided, and
temporal action editing (TVE, RVE, TAE). It contains 1,080 items, 30 per task--law cell
(\cref{fig:teaser}). Each inference path is a single model call whose prompt states the
full sequence of operations. The 360 Commutativity and Non-commutativity items each have
two paths, A and B, that apply the same operations in opposite orders from the same start,
settings, and seed, giving 1,440 paths in total. Two curators manually selected all 1,374 input
assets, wrote every prompt and expected outcome, and confirmed each item after a full audit
(\cref{sec:human_ai_construction}).

A two-stage judge scores each video (\cref{sec:eval_judge}): a vision-language model answers
neutral questions about one video at a time, blind to the law, the prompt, and the other
path, and code then decides whether the law holds. Multimodal large language model (MLLM) judges are not reliable by
default~\cite{matsuda2026slvmeval,song2025vfeval}, so we validate ours on 54 controls with
known verdicts and against blinded human ratings of a stratified sample
(\cref{sec:eval_checks}). Our contributions are threefold:
\begin{enumerate}
  \item We formalize relational instruction following in video generation and editing as
  six algebraic laws, turning ``does it look right?'' into checkable claims about single
  outputs and pairs of outputs. VideoGEAR has 1,080 human-curated items (30 per task--law
  cell, 360 with matched A/B paths), built from 1,374 input assets, each used once.
  \item We propose a two-stage judge, validate it against known-verdict controls and blinded
  human ratings, and use it to score 10 open models on 27 model--task pairs, plus the closed
  Gemini Omni 1.2 Flash on a 72-item subset.
  \item We find that no evaluated model follows these instructions reliably. Human raters
  pass 10.8\% of a weighted sample of open-model outputs, and no law except Identity exceeds
  6.4\%. By the judge, the closed model passes 44\% of its subset but only 3 of 24 text- and
  reference-guided edits. Most failures precede the law itself: of human-labelled two-step
  paths, 65\% fail at the start state and 29\% at the first step.
\end{enumerate}
\section{Related Work}
\label{sec:related}
\subsection{Video Generation Benchmarks}
Generation benchmarks split quality and prompt alignment into many dimensions, increasingly
scored by multimodal judges and validated against human ratings. VBench~\cite{huang2024vbench}
defines 16 quality dimensions; VBench++~\cite{huang2025vbenchpp} adds image-to-video, and
VBench-2.0~\cite{zheng2025vbench2} intrinsic faithfulness such as physics and commonsense.
VGA-Bench~\cite{jiang2026vgabench} adds aesthetics, Video-Bench~\cite{han2025videobench} uses
MLLM judges for all dimensions, Stable Cinemetrics~\cite{chatterjee2025cinemetrics} covers
professional filmmaking controls, and UniVBench~\cite{wei2026univbench} evaluates understanding,
generation and editing together. Prompt-level benchmarks test compositions
(T2V-CompBench~\cite{sun2025t2vcompbench}), event completion (StoryEval~\cite{wang2025storyeval}),
long narratives~\cite{feng2026narrlv,zheng2026locot2vbench} and social reasoning
(SVBench~\cite{peng2026svbench}). Reference-based
benchmarks~\cite{yuan2025opens2vnexus,li2026omnivbench,bugliarello2026wyd,zhu2026omnihuman,wei2026ref4dvideobench}
score subject consistency, reference types, human-centric generation and agreement with reference videos;
VMBench~\cite{ling2025vmbench} targets motion, and audio-video
benchmarks~\cite{hua2026vabench,zhou2026avgenbench,cao2026t2avcompass} joint generation. All of
them score each video on its own; none tests whether the outputs of alternative operation
sequences relate as they should.

\subsection{Video Editing Benchmarks}
Editing benchmarks score instruction compliance, fidelity to the source and locality of the
change. EditBoard~\cite{chen2025editboard} groups automatic metrics into four dimensions,
VE-Bench~\cite{sun2025vebench} learns a human-aligned quality measure,
FiVE-Bench~\cite{li2025fivebench} gives object-level prompt pairs with masks,
IVEBench~\cite{chen2026ivebench} covers 35 editing subcategories, and
VEFX-Bench~\cite{gao2026vefxbench} scores instruction following, rendering quality and edit
exclusivity on human-annotated edits. Further benchmarks target egocentric
editing~\cite{li2026egoedit}, come with large editing
datasets~\cite{ju2026editverse,he2026openve3m,liang2026goku,zi2025senorita}, or evaluate motion
transfer~\cite{shi2025det}, object removal with shadows~\cite{ekin2026beyondmasks}, cinematic
compilation~\cite{zhang2026cinebench}, vlog editing~\cite{liu2026vlogreward}, scene-text
editing~\cite{chen2026vitexbench} and joint image and video editing~\cite{jiang2026unieditbench}.
CoVEBench~\cite{wu2026covebench} compares one call that performs a compound edit with a sequence
of calls, and MMLVE-Bench~\cite{wu2026thinkingonshots} requires that several edits in one request do not
interfere. Edit
exclusivity and background preservation~\cite{gao2026vefxbench,li2025fivebench,chen2026ivebench}
correspond to our Identity law on unedited regions; we test the relations between declared
states and between opposite orders, for all six laws and six task families.

\subsection{Rules and Reasoning in Generated Video}
A newer line of work checks whether a video obeys a stated rule.
RULER-Bench~\cite{he2025rulerbench} scores cognitive rules with an MLLM checklist;
TiViBench~\cite{chen2026tivibench}, MME-CoF-Pro~\cite{qi2026mmecofpro} and
VWG-Bench~\cite{luo2026vwgbench} test visual reasoning; NeuS-V~\cite{sharan2025neusv} checks
temporal-logic specifications; TC-Bench~\cite{feng2024tcbench} tests whether a stated final scene
is reached; STEVO-Bench~\cite{ma2026stevobench} tests processes out of view; and
WorldReasonBench~\cite{wu2026worldreasonbench} tests future world states. These rules describe
the world that one video shows. Our laws describe how operations combine, the order laws are
checked across two independent outputs (a metamorphic relation~\cite{chen1998metamorphic}), and the law fixes the end state, so a video that shows
every event can still fail. Wang et al.~\cite{wang2026groupactions} test identity, inverse and
composition for navigation world models; Do-Undo Bench~\cite{mahajan2025doundo} tests one inverse
relation on images; Memory-V2V~\cite{lee2026memoryv2v} improves multi-turn video edits; and image
benchmarks test multi-round or chained
edits~\cite{ma2026i2ebench2,jia2025compbench,wang2025complexbenchedit}, but none tests whether the
order of two edits should change the result (\cref{tab:related}). Our judge follows
question-based evaluation~\cite{hu2023tifa,cho2024dsg}, applied to video by
VBench-2.0, RULER-Bench and OmniVBench, rather than learned scorers~\cite{he2024videoscore,he2025videoscore2}, with the safeguards of \cref{sec:eval_judge,sec:eval_checks}.

\section{Benchmark}
\label{sec:benchmark}

\begin{figure*}[!t]
\centering
\includegraphics[width=\textwidth]{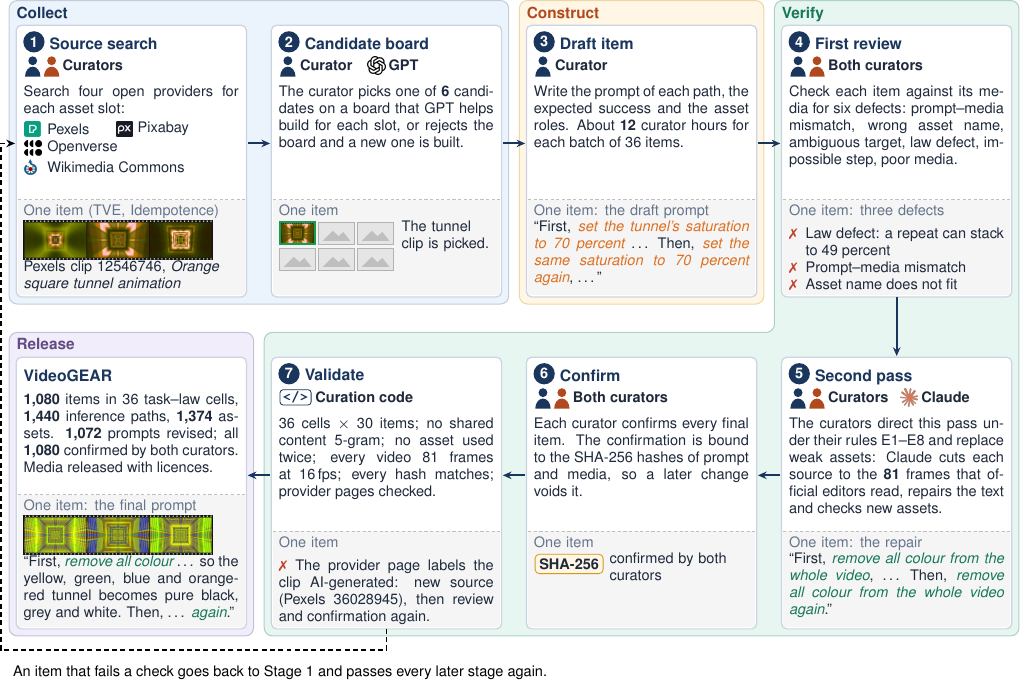}
\caption{\textbf{How the items are built.} Seven stages and who performs each; the grey
bands follow one real item (TVE, Idempotence).}
\label{fig:pipeline}
\end{figure*}

\subsection{Task and Law Definitions}
\label{sec:task_law_definitions}

VideoGEAR covers six task families, three for generation and three for editing. T2V
generates a video from a text description of the initial scene. SRVG adds one reference
image that fixes a subject's identity or appearance; it is not first-frame image-to-video
animation. MRVG adds two or three ordered reference images. TVE edits a source video from
text, and RVE from text plus one reference image; in two-operation RVE items, the image
serves one operation and the text the other, in either order. TAE takes the same inputs as
TVE but changes what happens rather than how things look: an action, its timing, or the
order of events. It uses each model's official instruction-editing interface. A model runs
a task only if its official interface accepts the task's inputs unchanged, without spatial
masks or extra assets. Poor results never exclude a task, and partial coverage is reported
in Tab.~S1 of the supplementary material.

Let $x$ be the scene's semantic state: the described initial scene for generation, and the
source video for editing. Let $f$ and $g$ be operations, $w_a$ and $w_b$ two writes to the
same property, and $I$ the identity operation; $g(f(x))$ applies $f$, then $g$. We write
$u \approx v$ when $u$ and $v$ agree on the item's declared visible attributes; pixel
equality is not required. Every operation must keep what the item declares as preserved,
and every required intermediate event must be visible: a correct final frame does not
excuse a missing step. Identity keeps the declared properties and the source motion,
though natural background motion may continue. \Cref{fig:teaser} gives each law's formula.
The Law score checks that the declared state holds unchanged in every frame (Identity);
the repeated operation adds no change (Idempotence); the end state equals the start
(Inverse); both paths end in the same state (Commutativity); the paths end in different
states, each with its later step on top (Non-commutativity); and only the last write
remains, with no trace of the earlier one (LWW). Tab.~S2 of the supplementary material
lists these checks. For Inverse, each item's prompt specifies the restoring operation
$f^{-1}$; for Non-commutativity, the two paths must differ in the declared, visible way.

\subsection{Controlled Inference Paths}
\label{sec:controlled_paths}

Each inference path is one independent model call whose prompt states the full sequence
of operations. No model runs in an external loop, and no Path~A output feeds Path~B.
Identity, Idempotence, Inverse, and LWW use one path; Commutativity and Non-commutativity
use two, with Path~A asking for $f$ then $g$ and Path~B for $g$ then $f$. The paths share
the model, generation settings, initial inputs, reference-image order, and seed, and for
open models also the host and GPU slot. Neither prompt mentions the other path, the law,
or the answer key (\cref{fig:teaser}). Every path runs once with fixed seed~0. Prompts use
order words (``first'', ``then'') and visible scene anchors, never absolute times. Each
open model runs its official checkpoint with pinned code, its official prompt enhancer
disabled, and its native output format (run conditions in Sec.~B and Tab.~S3 of the
supplementary material).

\begin{figure*}[!t]
\centering
\includegraphics[width=\textwidth]{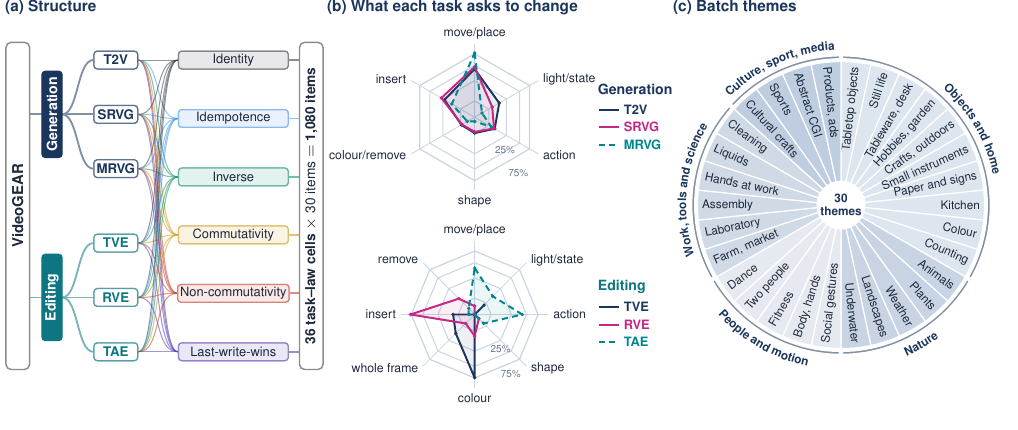}\par\nointerlineskip\vspace{10pt}
\caption{\textbf{Statistics of VideoGEAR.} \textbf{(a)} Structure: each task family is
crossed with all six laws, giving 36 task--law cells of 30 items. \textbf{(b)} Share of each
kind of requested operation among the 300 operations of a task family (Identity items
request none), for generation (top) and editing (bottom); each radar shows only the kinds
that occur in its group, and the radius follows the square root of the share.
\textbf{(c)} The 30 batch themes in five groups; each theme gives one item per task--law
cell.}
\label{fig:statistics}\vspace{-10pt}
\end{figure*}

\subsection{Asset Collection}
\label{sec:asset_collection}

The 1,374 input assets (540 source videos and 834 reference images) come from
Pexels~\cite{pexels} (1,270), Wikimedia Commons~\cite{wikimediacommons} (91),
Pixabay~\cite{pixabay} (11), and, via Openverse~\cite{openverse}, Museums Victoria and
Flickr (one each). Each asset is used once and keeps its provider licence on record. The
release provides code, prompts, item metadata, the media with their provider licences, and a
tool that downloads each asset from its provider, rebuilds our version, and checks it against
the benchmark copy (all 1,374 rebuilt on 2026-11-14). Every source video is cut to one window that the
official editing interfaces read in full: silent, $1280 \times 720$, 81 frames at
16\,fps (5.0625\,s), with every target large and in view in the first and last second.

\subsection{Curation and Review}
\label{sec:human_ai_construction}

Two curators built all 30 batches (\cref{fig:pipeline}). For each asset slot, a curator
chose one clip or image from a board of six candidates and wrote each path's prompt and
the expected success. Each curator then reviewed their own items, and then the other's,
against the media for six kinds of defect, most often a prompt mismatched to its media or
an asset name that misdescribed the asset. In a second pass, the curators applied eight
evaluability rules of their own (e.g., every target covers about 1/20 of the
frame or more, the final state differs visibly from the start in a single frame, and no step
depends on sound or on reading text) and replaced weak assets. On their instructions,
Claude Opus~5.5 cut each source to its window, repaired the text, checked each new asset,
and restated every expected success as short facts: the start state, each event in order,
and the final state. Both curators then confirmed every final item, bound to the SHA-256
hashes of its prompt and media, and code validated the full set (\cref{fig:pipeline},
stage~7). Sec.~A of the supplementary material lists the eight rules and further details.

\subsection{Dataset Statistics}
\label{sec:dataset_statistics}

Every task--law cell holds 30 items, so each task and each law has 180
(\cref{fig:statistics}a); the 720 single-path and 360 paired items give 1,440 inference
paths. We sorted the 1,800 requested operations (two per item; Identity items request
none) into eight kinds (\cref{fig:statistics}b). Move or place dominates every generation
task, while TVE mostly recolours (75\%), RVE mostly inserts the referenced object (77\%),
and TAE mostly changes an action or moves an object (82\%). The mix is more even across
laws, so no law's result rests on one kind of edit. The 30 themes range from tabletop
objects, plants, and animals to dance, laboratory work, and computer graphics
(\cref{fig:statistics}c). A single call's prompt averages 95.4 words (Tab.~S1). Sec.~A and
Fig.~S1 of the supplementary material give media and text statistics and the motion of
the source videos.
\section{Evaluation and Results}
\label{sec:evaluation}
\label{sec:results}

\begin{table*}[t]
  \caption{The judge's ranking of the models within each task, by Overall. Bold marks the best value in each
  column within a task; Scene and Visual, in grey, did not pass the validation gate; $\pm$ is half the width of the 95\% item-bootstrap interval, and Rank is the 95\% bootstrap
  interval of the model's rank. The tinted row is the judge's first place.}
  \label{tab:results_by_task}
  \begin{minipage}[c]{0.59\textwidth}
  \scriptsize
  \setlength{\tabcolsep}{3pt}
\begin{tabular}{lccccccc}
\toprule
 & & \multicolumn{4}{c}{Judge scores} & \multicolumn{2}{c}{Summary} \\
\cmidrule(lr){3-6}\cmidrule(lr){7-8}
Model & Rank & Law $\uparrow$ & Operation $\uparrow$ & \textcolor{rvmuted}{Scene $\uparrow$} & \textcolor{rvmuted}{Visual $\uparrow$} & Overall $\uparrow$ & Success $\uparrow$ \\
\midrule
\rowcolor{rvnavybg}\multicolumn{8}{c}{\textit{Text-to-Video Generation (T2V)}} \\
\midrule
\rowcolor{rvcream}LTX-2.5 & 1 & \textbf{.426}{\tiny$\pm$.051} & \textbf{.606}{\tiny$\pm$.054} & {\color{rvmuted}.516{\tiny$\pm$.049}} & {\color{rvmuted}.997{\tiny$\pm$.004}} & \textbf{.509}{\tiny$\pm$.043} & \textbf{.228}{\tiny$\pm$.064} \\
Lance-3B & 2--4 & .351{\tiny$\pm$.044} & .356{\tiny$\pm$.054} & {\color{rvmuted}.512{\tiny$\pm$.048}} & {\color{rvmuted}.960{\tiny$\pm$.019}} & .328{\tiny$\pm$.044} & .117{\tiny$\pm$.047} \\
Bernini-R-1.3B & 2--5 & .324{\tiny$\pm$.044} & .347{\tiny$\pm$.051} & {\color{rvmuted}.401{\tiny$\pm$.043}} & {\color{rvmuted}.985{\tiny$\pm$.012}} & .306{\tiny$\pm$.040} & .100{\tiny$\pm$.042} \\
Wan2.1-VACE-1.3B & 2--5 & .382{\tiny$\pm$.044} & .306{\tiny$\pm$.054} & {\color{rvmuted}.554{\tiny$\pm$.048}} & {\color{rvmuted}.957{\tiny$\pm$.020}} & .303{\tiny$\pm$.043} & .117{\tiny$\pm$.047} \\
LoomVideo & 3--5 & .315{\tiny$\pm$.046} & .278{\tiny$\pm$.052} & {\color{rvmuted}.553{\tiny$\pm$.046}} & {\color{rvmuted}.992{\tiny$\pm$.008}} & .272{\tiny$\pm$.043} & .117{\tiny$\pm$.047} \\
SANA-Video2B & 6--7 & .258{\tiny$\pm$.037} & .218{\tiny$\pm$.045} & {\color{rvmuted}.431{\tiny$\pm$.050}} & {\color{rvmuted}.944{\tiny$\pm$.020}} & .212{\tiny$\pm$.033} & .050{\tiny$\pm$.031} \\
Cosmos3-Edge & 6--7 & .261{\tiny$\pm$.037} & .226{\tiny$\pm$.046} & {\color{rvmuted}.340{\tiny$\pm$.048}} & {\color{rvmuted}.932{\tiny$\pm$.022}} & .209{\tiny$\pm$.032} & .039{\tiny$\pm$.025} \\
\midrule
\rowcolor{rvnavybg}\multicolumn{8}{c}{\textit{Single-Reference Video Generation (SRVG)}} \\
\midrule
\rowcolor{rvcream}Bernini-R-1.3B & 1 & .354{\tiny$\pm$.042} & \textbf{.390}{\tiny$\pm$.052} & {\color{rvmuted}.572{\tiny$\pm$.047}} & {\color{rvmuted}.983{\tiny$\pm$.012}} & \textbf{.353}{\tiny$\pm$.040} & .106{\tiny$\pm$.044} \\
Wan2.1-VACE-1.3B & 2--3 & \textbf{.382}{\tiny$\pm$.044} & .325{\tiny$\pm$.053} & {\color{rvmuted}.367{\tiny$\pm$.033}} & {\color{rvmuted}.978{\tiny$\pm$.015}} & .303{\tiny$\pm$.040} & \textbf{.122}{\tiny$\pm$.047} \\
Phantom-Wan-1.3B & 2--3 & .367{\tiny$\pm$.042} & .292{\tiny$\pm$.050} & {\color{rvmuted}.520{\tiny$\pm$.044}} & {\color{rvmuted}.943{\tiny$\pm$.024}} & .289{\tiny$\pm$.038} & .106{\tiny$\pm$.042} \\
\midrule
\rowcolor{rvnavybg}\multicolumn{8}{c}{\textit{Multi-Reference Video Generation (MRVG)}} \\
\midrule
\rowcolor{rvcream}Bernini-R-1.3B & 1--3 & .290{\tiny$\pm$.042} & \textbf{.289}{\tiny$\pm$.052} & {\color{rvmuted}.390{\tiny$\pm$.032}} & {\color{rvmuted}.981{\tiny$\pm$.014}} & \textbf{.263}{\tiny$\pm$.038} & .067{\tiny$\pm$.036} \\
Wan2.1-VACE-1.3B & 1--4 & \textbf{.376}{\tiny$\pm$.045} & .237{\tiny$\pm$.045} & {\color{rvmuted}.276{\tiny$\pm$.026}} & {\color{rvmuted}.992{\tiny$\pm$.008}} & .243{\tiny$\pm$.034} & .061{\tiny$\pm$.036} \\
LoomVideo & 1--4 & .317{\tiny$\pm$.045} & .239{\tiny$\pm$.047} & {\color{rvmuted}.350{\tiny$\pm$.035}} & {\color{rvmuted}.979{\tiny$\pm$.015}} & .235{\tiny$\pm$.037} & .078{\tiny$\pm$.039} \\
Phantom-Wan-1.3B & 2--4 & .332{\tiny$\pm$.047} & .207{\tiny$\pm$.047} & {\color{rvmuted}.344{\tiny$\pm$.032}} & {\color{rvmuted}.940{\tiny$\pm$.025}} & .218{\tiny$\pm$.039} & \textbf{.089}{\tiny$\pm$.042} \\
\midrule
\rowcolor{rvnavybg}\multicolumn{8}{c}{\textit{Text-Guided Video Editing (TVE)}} \\
\midrule
\rowcolor{rvcream}Bernini-R-1.3B & 1--3 & .338{\tiny$\pm$.044} & \textbf{.212}{\tiny$\pm$.054} & {\color{rvmuted}.557{\tiny$\pm$.044}} & {\color{rvmuted}.892{\tiny$\pm$.032}} & \textbf{.236}{\tiny$\pm$.046} & .111{\tiny$\pm$.047} \\
LoomVideo & 1--3 & \textbf{.346}{\tiny$\pm$.047} & .189{\tiny$\pm$.053} & {\color{rvmuted}.591{\tiny$\pm$.045}} & {\color{rvmuted}.949{\tiny$\pm$.022}} & .224{\tiny$\pm$.048} & \textbf{.133}{\tiny$\pm$.047} \\
JoyAI-Video-Edit & 1--3 & .342{\tiny$\pm$.045} & .186{\tiny$\pm$.053} & {\color{rvmuted}.566{\tiny$\pm$.042}} & {\color{rvmuted}.878{\tiny$\pm$.032}} & .216{\tiny$\pm$.045} & .117{\tiny$\pm$.047} \\
Lance-3B & 4 & .303{\tiny$\pm$.035} & .132{\tiny$\pm$.037} & {\color{rvmuted}.400{\tiny$\pm$.051}} & {\color{rvmuted}.787{\tiny$\pm$.041}} & .164{\tiny$\pm$.029} & .033{\tiny$\pm$.025} \\
SANA-Streaming & 5 & .254{\tiny$\pm$.032} & .097{\tiny$\pm$.035} & {\color{rvmuted}.502{\tiny$\pm$.049}} & {\color{rvmuted}.825{\tiny$\pm$.040}} & .131{\tiny$\pm$.027} & .022{\tiny$\pm$.022} \\
\midrule
\rowcolor{rvnavybg}\multicolumn{8}{c}{\textit{Reference-Guided Video Editing (RVE)}} \\
\midrule
\rowcolor{rvcream}Bernini-R-1.3B & 1 & \textbf{.292}{\tiny$\pm$.040} & \textbf{.285}{\tiny$\pm$.053} & {\color{rvmuted}.568{\tiny$\pm$.038}} & {\color{rvmuted}.954{\tiny$\pm$.021}} & \textbf{.272}{\tiny$\pm$.038} & \textbf{.028}{\tiny$\pm$.022} \\
JoyAI-Video-Edit & 2--3 & .289{\tiny$\pm$.039} & .209{\tiny$\pm$.047} & {\color{rvmuted}.524{\tiny$\pm$.034}} & {\color{rvmuted}.918{\tiny$\pm$.026}} & .216{\tiny$\pm$.033} & .022{\tiny$\pm$.019} \\
LoomVideo & 2--3 & .282{\tiny$\pm$.042} & .181{\tiny$\pm$.043} & {\color{rvmuted}.526{\tiny$\pm$.040}} & {\color{rvmuted}.985{\tiny$\pm$.011}} & .198{\tiny$\pm$.033} & .017{\tiny$\pm$.019} \\
\midrule
\rowcolor{rvnavybg}\multicolumn{8}{c}{\textit{Temporal Action Editing (TAE)}} \\
\midrule
\rowcolor{rvcream}Bernini-R-1.3B & 1 & .335{\tiny$\pm$.041} & \textbf{.383}{\tiny$\pm$.050} & {\color{rvmuted}.703{\tiny$\pm$.042}} & {\color{rvmuted}.912{\tiny$\pm$.026}} & \textbf{.353}{\tiny$\pm$.038} & \textbf{.094}{\tiny$\pm$.042} \\
Lance-3B & 2--4 & .293{\tiny$\pm$.036} & .249{\tiny$\pm$.048} & {\color{rvmuted}.620{\tiny$\pm$.050}} & {\color{rvmuted}.850{\tiny$\pm$.038}} & .252{\tiny$\pm$.037} & .044{\tiny$\pm$.031} \\
LoomVideo & 2--4 & \textbf{.343}{\tiny$\pm$.038} & .221{\tiny$\pm$.053} & {\color{rvmuted}.785{\tiny$\pm$.040}} & {\color{rvmuted}.944{\tiny$\pm$.022}} & .247{\tiny$\pm$.043} & .072{\tiny$\pm$.036} \\
JoyAI-Video-Edit & 2--4 & .279{\tiny$\pm$.039} & .226{\tiny$\pm$.051} & {\color{rvmuted}.684{\tiny$\pm$.039}} & {\color{rvmuted}.797{\tiny$\pm$.036}} & .232{\tiny$\pm$.040} & .056{\tiny$\pm$.031} \\
SANA-Streaming & 5 & .318{\tiny$\pm$.035} & .169{\tiny$\pm$.046} & {\color{rvmuted}.720{\tiny$\pm$.044}} & {\color{rvmuted}.803{\tiny$\pm$.039}} & .200{\tiny$\pm$.034} & .033{\tiny$\pm$.025} \\
\bottomrule
\end{tabular}
  \end{minipage}\hfill
  \begin{minipage}[c]{0.39\textwidth}
  \captionsetup{skip=4pt}
  \centering
  \caption{Human check per task: mean human and judge Overall, and their Spearman $\rho_s$.}
  \label{tab:human_by_task}
  \scriptsize
  \begin{tabular*}{\linewidth}{@{\extracolsep{\fill}}lcccc@{}}
  \toprule
  Task & Units & $\bar{O}_{\text{Human}}$ & $\bar{O}_{\text{Judge}}$ & $\rho_s$ \\
  \midrule
  T2V  & 48 & .292 & .330 & .761 \\
  SRVG & 36 & .260 & .296 & .541 \\
  MRVG & 36 & .210 & .241 & .714 \\
  TVE  & 36 & .209 & .232 & .485 \\
  RVE  & 36 & .269 & .253 & .451 \\
  TAE  & 36 & .278 & .246 & .775 \\
  \bottomrule
  \end{tabular*}

  \vspace{8pt}
  \caption{Judge--reference agreement per score, against rater--rater agreement; grey
  scores fail the validation gate; $\alpha$: Krippendorff ($\kappa$ for Success).}
  \label{tab:agreement}
  \setlength{\tabcolsep}{4pt}
  \begin{tabular*}{\linewidth}{@{\extracolsep{\fill}}lccccc@{}}
  \toprule
  & \multicolumn{2}{c}{Judge--human (228)} & \multicolumn{2}{c}{Human--human (72)} & \\
  \cmidrule(lr){2-3}\cmidrule(lr){4-5}
  Score & Agreement & $\rho_s$ & Agreement & $\alpha$ & Gate \\
  \midrule
  Law       & 75.0\% & 0.40 & 87.5\% & 0.88 & judge \\
  Operation & 68.9\% & 0.68 & 80.6\% & 0.75 & judge \\
  \textcolor{rvmuted}{Scene}  & \textcolor{rvmuted}{50.4\%} & \textcolor{rvmuted}{0.50} & \textcolor{rvmuted}{62.5\%} & \textcolor{rvmuted}{0.74} & \textcolor{rvmuted}{human} \\
  \textcolor{rvmuted}{Visual} & \textcolor{rvmuted}{47.4\%} & \textcolor{rvmuted}{0.29} & \textcolor{rvmuted}{55.6\%} & \textcolor{rvmuted}{0.74} & \textcolor{rvmuted}{human} \\
  Overall   & --     & 0.65 & --     & 0.85 & --    \\
  Success   & 93.9\% & --   & 98.6\% & 0.93 & --    \\
  \bottomrule
  \end{tabular*}

  \vspace{8pt}
  \caption{Ablations on the same paths: the rate with the change (Abl.) and with the
  seed~0 call (Base); rows are defined in \cref{sec:results_ablations}. Paired,
  item-clustered bootstrap; Holm-corrected $p$; judge answers.}
  \label{tab:ablations}
  \setlength{\tabcolsep}{2pt}
  \adjustbox{max width=\linewidth}{%
\begin{tabular}{@{}llrrrlr@{}}
\toprule
Change & Outcome & Paths & Abl. & Base & Diff.\ (95\% CI) & $p_{\mathrm{Holm}}$ \\
\midrule
Seeds & finals right & 672 & .501 & .479 & +.022 ($-$.017, .063) & -- \\
\addlinespace
Step 1 & end state & 289 & .529 & .412 & +.118 (.063, .177) & $<$.001 \\
 & step seen & 287 & .335 & .286 & +.049 (.011, .087) & .031 \\
\addlinespace
Temporal & end state & 294 & .418 & .435 & $-$.017 ($-$.064, .030) & .516 \\
 & step seen & 294 & .197 & .184 & +.014 ($-$.020, .046) & .465 \\
 & start+final & 252 & .171 & .135 & +.036 (.000, .073) & .056 \\
\addlinespace
Chain & 2nd reading & 156 & .353 & .301 & +.051 ($-$.019, .123) & .330 \\
\bottomrule
\end{tabular}%
  }
  \end{minipage}
\end{table*}
\paragraph{Models.}
We evaluate 10 open models: seven from industry labs (Bernini-R-1.3B~\cite{bernini2026}, Cosmos3-Edge~\cite{nvidia2026cosmos3,nvidia2026cosmos3edge},
JoyAI-Video-Edit~\cite{xiao2026joyaivideoedit}, Lance-3B~\cite{fu2026lance}, LTX-2.5~\cite{hacohen2026ltx2,lightricks2026ltx25card},
Phantom-Wan-1.3B~\cite{liu2025phantom} and Wan2.1-VACE-1.3B~\cite{jiang2025vace}) and three from academia--industry
collaborations (LoomVideo~\cite{wu2026loomvideo}, SANA-Streaming~\cite{zhao2026sanastreaming} and SANA-Video2B~\cite{chen2026sanavideo}). Together they cover
27 model--task pairs, which gives 4,860
item--model units and 6,480 paths at seed~0. Every call ran through the model's official interface,
and all calls were accepted as technically valid videos; semantic and law failures stay in the
results. We also run one closed model, Gemini Omni 1.2 Flash~\cite{google2026geminiomni}, through its official API
on a fixed random subset of 72 items, two from each task--law cell, with the same prompts and judge. It
returns no video for one item, and its outputs are not in the human sample (Sec.~G of the supplementary material).

\noindent\textbf{Rule Records and Questions.}
Each item has one rule record, bound to the hash of its prompt, that turns its expected success
into questions about what a video shows: the start state of each element, each requested event,
their order, the final state, what must stay or must not appear, and stated details. Every value
question offers neutral options, including ``something else'', and answers are literal. Over the
6,480 paths the judge answers 79,651 questions.

\subsection{Two-Stage Judge}
\label{sec:eval_judge}

\textbf{Stage 1: perception.} Qwen3.8-27B~\cite{qwen2026qwen38,qwen2026qwen38card} (thinking off, greedy decoding)
answers the questions of one video at a time and never sees the law, the prompt, the expected
answers, the other path or the model name. It receives frames at 4\,fps plus the last frame and the
first and last frames as stills, all at long side 896 pixels, the references with neutral labels
and, for editing items, the source at the same times. All calls ran on one whole H100 GPU.
\textbf{Stage 2: code.} Deterministic code turns the answers into scores and checks the states that
each law constrains (\cref{sec:task_law_definitions}); a paired law gets one Law score for the pair.

\subsection{Scores}
\label{sec:eval_scores}

Each item gets four scores from 1 to 5, each owned by its own questions and reported in $[0,1]$ as
$v_s = (S_s - 1)/4$: \emph{Law Adherence} covers the constrained states and their order,
\emph{Operation Accuracy} whether the operation was carried out on the right target with its stated
details, and \emph{Scene Fidelity} everything else the prompt states; each falls with the number of its
failed questions. \emph{Visual Quality} is the worst rendering defect the judge
reports. Overall caps the two scores that a video could earn without doing the operation:
\begin{equation}
  \mathrm{Overall}(i) = \tfrac{1}{4}\big[v_{\text{law}} + v_{\text{op}}
  + \min(v_{\text{scene}}, v_{\text{op}}) + \min(v_{\text{vis}}, v_{\text{op}})\big].
\end{equation}
An item succeeds only when every Law and Operation question of each of its paths is answered as
expected. Model scores are means over the items of each task (180), with percentile item-bootstrap
intervals (2,000 replicates); we compare models only within a task.

\subsection{Checks on the Judge}
\label{sec:eval_checks}

\textbf{Controls and repeatability.} Of 54 control videos with known expected behaviour
(noise, unedited sources, mismatched records, real clips, and others), 52 behave as
expected. The judge fails one of the 7 real clips on its order question and passes one
video whose forward step we cut out, because the sampled frames miss the cut. Two further
runs on 282 units (the human sample and the controls) gave identical answers, verdicts,
and scores, bounding the rate of changed verdicts below 1.06\% at 95\% confidence.

\begin{figure*}[t]
  \centering
  \includegraphics[width=\textwidth]{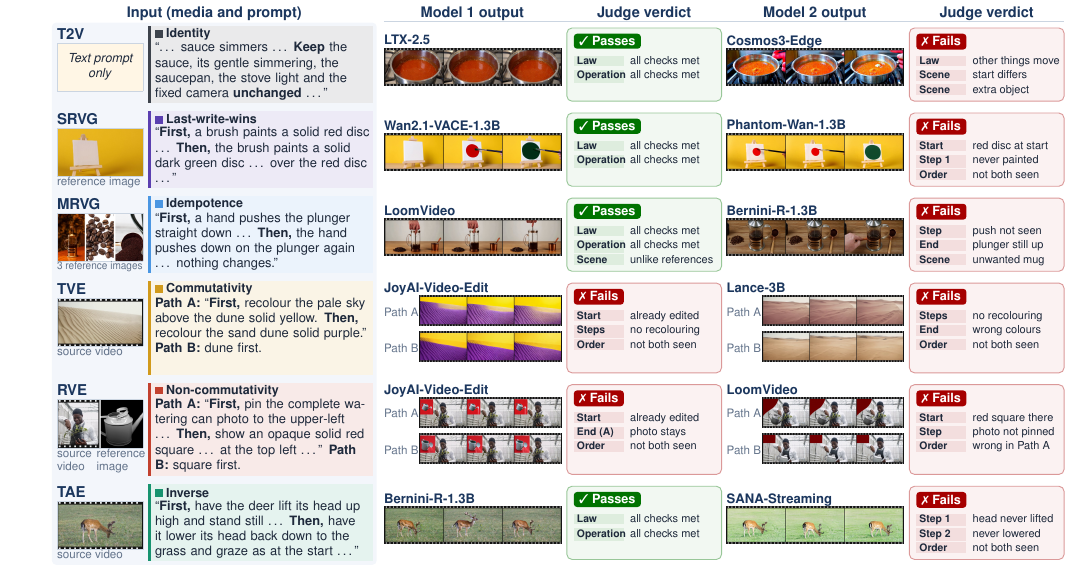}
\caption{\textbf{One item per task, run by two models, with the judge's verdict.} Left:
  input media and instruction. Right: first, middle, and last frames of each output (one
  strip per path for paired laws) with the judge's Success verdict and checks.
  Hand-picked examples of real outputs, not a random sample. Failures differ: the edit
  never appears (Lance-3B, TVE), the requested state is present from the first frame
  (JoyAI-Video-Edit, TVE and RVE), or the step never happens (Bernini-R-1.3B, MRVG).}
  \label{fig:examples}
\end{figure*}

\noindent\textbf{Human check.} Blind to the judge, the two curators answered the same
questions for a stratified random sample of 228 item--model units (3,786 questions), drawn from the 1,044
items outside the 36 used to develop the question templates. Both rated 72 units, and
their disputed answers were settled on a second look into a reference label. The raters
agree on Success on 71 of the 72 shared units.

\noindent\textbf{Validation gate.} A score is judge-primary when, on its questions,
judge--reference agreement is at most 5 points below rater--rater agreement, sensitivity
and specificity are each at least 0.75, and its controls show at most 10\% false passes
and at least 80\% real-clip passes. Otherwise, we report the judge's numbers beside the
human estimate (Tabs.~\hyperref[tab:results_by_task]{2} and~\hyperref[tab:human_by_task]{3}). The 5-point and control
limits were fixed before rating. Law Adherence passes at $-$4.7 points (95\% interval
$-$9.7 to 0.3), a margin of one question, with sensitivity 0.82 and specificity 0.85;
Operation Accuracy passes at $-$4.2 points ($-$9.8 to 1.4), with 0.76 and 0.85. Scene
Fidelity ($-$6.3, specificity 0.70, real clips 3 of 7) and Visual Quality ($-$11.1,
specificity 0.17) are human-primary (Tab.~\hyperref[tab:agreement]{4}): the judge misses most visual
defects the raters report. On Success, the judge agrees with the reference on 93.9\% of
units ($\kappa=0.65$, 0.45 to 0.81). It rarely passes a failing unit (5 of 204) but finds
only 15 of the 24 passes, so its Success Rate is conservative.

\noindent\textbf{Baseline.} A VQAScore-style~\cite{lin2024vqascore} direct-question
baseline gives the same model the same frames, source, and references, but no rule
record. For each path it asks whether the video follows the path's prompt and passes it
when ``yes'' is more probable than ``no''; a paired unit needs both paths to pass. It
agrees with the reference on 80.7\% of units ($\kappa=0.29$); the judge leads by
$+13.2$ points (7.5 to 18.9) and $+0.36$ in $\kappa$ (0.13 to 0.58). Since always
answering ``fail'' already agrees on 89.5\%, $\kappa$ is the fairer comparison.

\subsection{Scores by Task and Law}
\label{sec:results_scores}

\textbf{Overall.} No evaluated model follows these instructions reliably. On the human
labels, weighted to the sampling frame, 10.8\% of units succeed (95\% interval 7.8 to
13.8; judge 8.1\%), mostly on Identity (53.6\%); no other law exceeds 6.4\%. By the judge,
the best open-model Success Rate is 0.228 (LTX-2.5, T2V) and 0.133 in editing
(LoomVideo, TVE). Looking right and doing what was asked are separate abilities: human
means are 0.713 for Visual Quality but 0.252 for Operation Accuracy. The judge reads
Visual Quality at 0.932, so we do not compare models on it.

\noindent\textbf{Ranking of open models.} Table~\hyperref[tab:results_by_task]{2} ranks models within
each task by the judge's Overall. LTX-2.5 leads T2V and Bernini-R-1.3B the other five
tasks, with rank interval 1 in SRVG, RVE, and TAE and overlapping rank intervals in
MRVG and TVE. The order depends on the score: on Success, Wan2.1-VACE-1.3B leads SRVG,
Phantom-Wan-1.3B MRVG, and LoomVideo TVE. Rank intervals reflect item variation only;
once our pairwise tests also account for the judge's per-model accuracy (Sec.~D and
Tab.~S10 of the supplementary material), no pairwise difference is established, so we
make no pairwise claims. The T2V lead is least certain, as the judge's Law specificity is
lowest for LTX-2.5 (0.64). Table~\hyperref[tab:human_by_task]{3} gives the human check per task.

\noindent\textbf{Closed model.} The closed model does better by the judge but still fails
most items. Gemini Omni 1.2 Flash passes 32 of its 72 subset items (0.444; the one item
with no video counts as a failure). Since the subset samples two items per task--law cell
at random, its Success outside the 36 judge-development items is estimated at 0.33 to 0.56
(95\% interval). Bernini-R-1.3B, the only open model covering all six tasks, passes 9 of
the same items. The gain is largest in generation (10 of 12 T2V, 8 SRVG, 7 MRVG items,
against at most 2 for any open model) and in TAE (4, against none). In TVE and RVE it
passes only 2 and 1 of 12, no more than the best open models, and only 1 of 12
Non-commutativity items. Its outputs are not in the human sample, so these figures are
uncorrected judge readings (Sec.~G of the supplementary material).

\noindent\textbf{Reading Law Adherence.} Law Adherence must be read against a video in
which nothing happens. Outside Identity, our rules give such a video 0.50 on Idempotence
and Inverse and 0.25 on the other three laws; the judge gives exactly these scores to 17
of our 20 unedited-source and frozen-frame controls (the other 3 score lower). Every open
model except LTX-2.5, and the human means, score at most 0.05 above these values
(Tab.~S11 of the supplementary material), so the Law score alone cannot separate a model
that fails to act from one that acts. Nor does order steer the end state: on the
law-constrained attributes, the two paths end alike in 55\% of Commutativity pairs and
60\% of Non-commutativity pairs (Sec.~E of the supplementary material). Identity
separates models most, from 0.733 (Wan2.1-VACE-1.3B) to 0.033 (SANA-Video2B), but the
judge reads it far below the raters (0.428 vs.\ 0.828), so that column reads low.
\subsection{Where the Chain Breaks}
\label{sec:results_chain}

\begin{figure}[t]
  \centering
  \includegraphics[width=\linewidth]{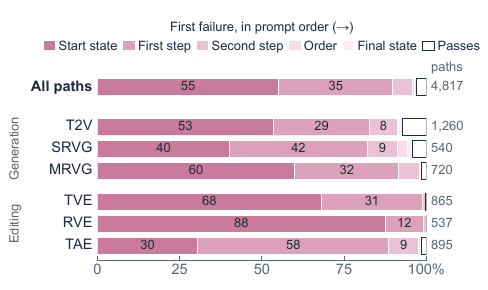}
  \caption{Where the chain breaks, by the judge: each task's two-step paths by the first question that
  fails (Passes: none fails), in percent; the right column counts the paths.}
  \label{fig:chain}
  \vspace{-0.2 cm}
\end{figure}

We follow each two-step path (one with two separate step questions: Inverse, LWW, and the
two order laws) through its questions in prompt order and record the first failure
(\cref{fig:chain}). Over 4,817 paths, the start state fails first in 55.1\%, the first
step in 34.7\%, and the second step in 6.1\%; only 2.9\% pass the whole chain. The human
labels agree: on 227 two-step paths from the human sample, 64.9\% fail first at the start
and 28.7\% at the first step, and the judge names the same stage for 81\%. Since models
fail early, fixing order alone would help few paths. By the judge, RVE and TVE fail mostly
at the start (87.5\% and 68.1\%), and TAE mostly at the first step (58.1\%);
\cref{fig:examples} shows both kinds. Failures occur in every operation kind, and neither
step order, the number of references, nor prompt length explains them (Sec.~E of the
supplementary material).

\subsection{Static Edits}
\label{sec:results_static}

Success asks for the process: the requested events, in order, from the right start. Editors can
instead show the final state from the first frame; such a video has the right end and no visible
change, so it does not succeed even though a user might accept it. We therefore report a second
reading beside the Success Rate: every final answer is right and Scene Fidelity is at least 3 of 5.
On the laws whose requested end differs from the start, all but Identity and Inverse (by task in Tab.~S12 of the
supplementary material), the two differ on editing tasks by a factor of about 20 (0.009 against
0.184), on generation tasks by 2.8 (0.069 against 0.190). Of the 287 editing units that pass the
second reading, 215 show the changed elements from the first frame, against 63 of 320 for
generation. The human labels agree: of the 72 editing units on these laws none succeeds, 14 pass the
second reading, and 12 of these are static.

\subsection{Ablations}
\label{sec:results_ablations}

To test what lies behind these failures, we ran four changes on a seeded draw of paths outside Identity with
JoyAI-Video-Edit, SANA-Streaming, LoomVideo and LTX-2.5, 1,538 calls in all (Tab.~\hyperref[tab:ablations]{5}),
with the analysis rules fixed before any output existed. Seeds~1 and~2 leave the pooled rate
unchanged ($+0.022$, $-0.017$ to $0.063$), but a single path keeps its outcome between two seeds in only
82 to 85\% of cases. Asked for the first step alone, models get its end state right more often
($+0.118$, $0.063$ to $0.177$): combining two steps costs something, but missing skill costs more, as
136 of 289 paths get the end state wrong even alone. Plain time words (``In the first half of the
video, \ldots'') change neither the end state ($-0.017$) nor how often the step is seen ($+0.014$), so
rewording the order does not remove the static edits. A second call on the first call's output changes the second reading little
($+0.051$, not significant), and only JoyAI-Video-Edit gains. In an agent check of 60 paths whose
verdict changed, about one change in ten is a judge error, in both directions.

\section{Conclusion}
\label{sec:conclusion}

VideoGEAR tests whether video generation and editing models keep the relations their
instructions define: six algebraic laws across six task families, in 1,080 human-curated items with
matched paths. A two-stage judge, checked against controls and human ratings, scores every output.
No evaluated model follows these instructions reliably: a closed model passes 44\% of a subset by the judge, and
most open-model paths fail before the law is in play, at the start state or first step. Editors often show the
requested end state with no change.
We release the benchmark (prompts, metadata and media) with its code and judge, so
future models can be measured on the same laws.

\noindent\textbf{Limitations.} Only two scores pass the validation gate, and narrowly; the
rest rely on an imperfect judge. Human validation is small (two curators, about 8 units
per model and task), each call uses one seed, and the closed model (72 items) is not in the
human sample. We test mainly single-call instructions and do not cover first-frame image-to-video, physics,
or world knowledge.
\section*{LLM Usage Statement}

The authors conceived and curated the benchmark, set its research questions, hypotheses, and claims,
and designed and directed all of the work. Two models are part of the method and are
described with it: the judge, Qwen3.8-27B (\cref{sec:evaluation}), and Qwen2.5-14B,
standing in for three paid prompt enhancers (Sec.~E of the supplementary material).
Separately, LLM tools from three providers served as interactive assistants on the authors'
instructions: Claude Opus~5.5 (Anthropic), GPT models (GPT~5.6, 6, and 6.1; OpenAI), and
DeepSeek-V4.1-Flash (DeepSeek).
\textbf{Claude} made the second-pass item edits under the curators' rules, built rule
records from the curators' expected successes, wrote and ran the judge, analysis, and
figure code, ran the closed model's calls under the authors' conditions, checked each
model's first outputs, read frames for the agent checks, searched the literature, drafted
and edited text, refined the wording of claims, and gave reviewer-style feedback.
\textbf{GPT models} helped build the asset candidate boards, drafted element lists and
rule-record audits, read the enhancer outputs blind (checked by the authors and Claude),
flagged possible errors (checked by Claude), wrote the open models' adapters, ran their
generation, and reviewed each batch. \textbf{DeepSeek} added leads to the curators' final
review.
The two curators chose every asset, wrote every prompt and expected outcome, and reviewed
and confirmed every item. The authors chose the judge design, models, and all run
conditions; set up and funded the closed model's API access and chose its subset size;
validated the judge against their own ratings; reviewed the code and results and had
issues fixed; revised the text themselves; and, with Claude, checked every citation. All
human ratings are the authors' own. The authors reviewed every output and take full
responsibility for all content.
{
    \small
    \bibliographystyle{ieeenat_fullname}
    \bibliography{main}
}

\clearpage
\setcounter{page}{1}
\maketitlesupplementary
\setcounter{section}{0}
\renewcommand{\thesection}{\Alph{section}}
\setcounter{figure}{0}
\renewcommand{\thefigure}{S\arabic{figure}}
\setcounter{table}{0}
\renewcommand{\thetable}{S\arabic{table}}

This supplement gives the material that the main paper leaves out: the task and law tables, two dataset panels,
six example items and the curation rules (\cref{sec:supp_data}), the models and their native output (\cref{sec:supp_models}), the
judge's instructions, one rule record and the controls (\cref{sec:supp_judge}), the full human check
(\cref{sec:supp_human}), further results (\cref{sec:supp_results}), the ablations by model (\cref{sec:supp_ablations}),
the closed model (\cref{sec:supp_closed}), and runs with prompt enhancers and 14B models (\cref{sec:supp_d328}).
The release holds the code with its README (\url{https://github.com/gaash-lab/VideoGEAR}), the media
(\url{https://huggingface.co/datasets/GAASH-Lab/VideoGEAR}), and one whole batch with every open
model's outputs and verdicts (where the task applies: each model is run on every task whose inputs its official
interface accepts unchanged) (\texttt{sample/index.html} in the repository).

\section{Dataset}
\label{sec:supp_data}

\begin{table*}[!t]
\centering
\caption{The six task families of VideoGEAR. Every task has 180 items, 30 per law, and 240 inference
paths (Commutativity and Non-commutativity give two paths per item), and uses the official model interface,
without spatial masks or extra assets. Words per call: mean words of the prompt that one call receives. Models:
evaluated models whose official interface takes the task's inputs.}
\label{tab:tasks}
\footnotesize
\setlength{\tabcolsep}{5pt}
\begin{tabular}{@{}llrrrr@{}}
\toprule
Task & Inputs & Source videos & Reference images & Words per call & Models \\
\midrule
Text-to-Video Generation (T2V) & Text & -- & -- & 77.7 & 7 \\
Single-Reference Video Generation (SRVG) & Text + 1 reference image & -- & 180 & 96.9 & 3 \\
Multi-Reference Video Generation (MRVG) & Text + 2--3 ordered reference images & -- & 474 & 123.7 & 4 \\
Text-Guided Video Editing (TVE) & Source video + text & 180 & -- & 77.4 & 5 \\
Reference-Guided Video Editing (RVE) & Source video + text + 1 reference image & 180 & 180 & 105.3 & 3 \\
Temporal Action Editing (TAE) & Source video + text & 180 & -- & 91.2 & 5 \\
\midrule
All tasks & & 540 & 834 & 95.4 & 10 \\
\bottomrule
\end{tabular}
\end{table*}

\textbf{Laws.} \Cref{tab:laws} lists, for each of the six laws, what the Law score checks; \cref{sec:task_law_definitions}
of the main paper states the same checks in its text, and \cref{fig:teaser} gives the formula of each law.

\begin{table}[!htb]
\centering
\footnotesize
\caption{The six algebraic laws and what the Law score checks.}
\label{tab:laws}
\begin{tabular}{@{}l>{\raggedright\arraybackslash}p{.64\linewidth}@{}}
\toprule
Law & Law score checks \\
\midrule
\lawmark{lawidentity}~Identity & The declared state holds, unchanged, in every frame. \\
\lawmark{lawidempotence}~Idempotence & The repeated operation adds no further change. \\
\lawmark{lawinverse}~Inverse & The end state equals the start state. \\
\lawmark{lawcomm}~Commutativity & Both paths end in the same state. \\
\lawmark{lawnoncomm}~Non-commutativity & The paths end in different states, each with its later step on top. \\
\lawmark{lawlww}~Last-write-wins & Only the last write remains, with no trace of the earlier one. \\
\bottomrule
\end{tabular}
\end{table}

\begin{figure*}[t]
\centering
\begin{minipage}[t]{\textwidth}
  {\sffamily\fontsize{7.4}{8.4}\selectfont\bfseries\color{rvnavy}(a) Prompt length in each task--law cell}\\[2pt]
  \includegraphics[width=\linewidth]{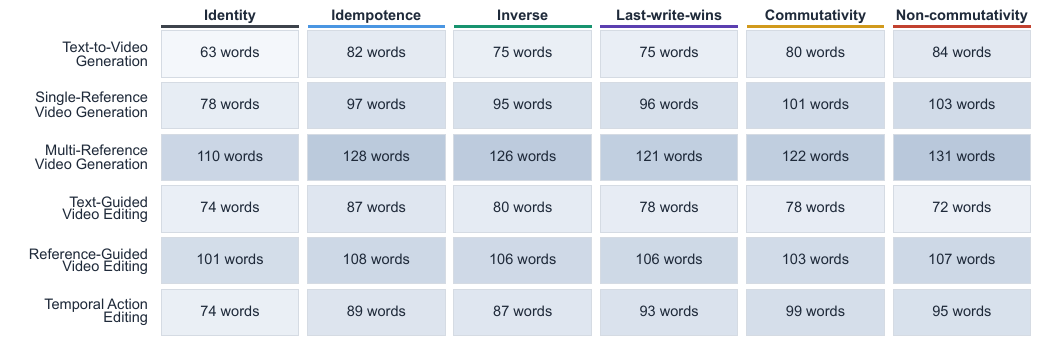}
\end{minipage}\\[6pt]
\begin{minipage}[t]{6.2cm}
  {\sffamily\fontsize{7.4}{8.4}\selectfont\bfseries\color{rvnavy}(b) Source-video motion}\\[2pt]
  \includegraphics[width=\linewidth]{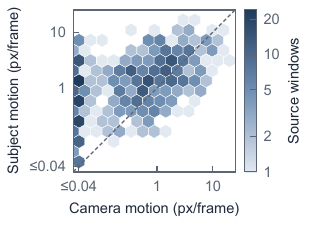}
\end{minipage}
\caption{\textbf{Prompt length and source motion} (extends \cref{fig:statistics}). \textbf{(a)} Mean words of
the prompt that one call receives, in each task--law cell (darker: longer). \textbf{(b)} Camera against subject
motion of the 540 source windows (dense optical flow, pixels per frame at $1280 \times 720$, log scales;
values below 0.04 are drawn at 0.04; the dashed line marks equal motion).}
\label{fig:supp_stats}
\end{figure*}

\textbf{Assets.} The window of each source video is chosen on dense frame sheets so that every target is
large, sharp and in view in the first and the last second; 109 sources are also cropped to 16:9. TAE sources
show visible motion that anchors the requested change, and some RVE sources are windows of still footage, which
we record as a condition. Reference images show one clear target, with a long side of 900 to 14,400 pixels
(median 3,840). The licences are the Pexels or Pixabay licence, a Creative Commons licence (CC BY 2.0 to 4.0,
CC0) or the public domain. Each item record stores the task, the law, the prompt, the expected success, the
asset roles and order, the provider and licence of every asset, and SHA-256 hashes of the prompt and of every
media file.

\textbf{Construction.} For each asset slot, a curator searched four open providers (Pexels~\cite{pexels}, Pixabay~\cite{pixabay},
Openverse~\cite{openverse} and Wikimedia Commons~\cite{wikimediacommons}) and chose one clip or image
from a candidate board of six options that GPT helped build; when no option fitted, the curator rejected the
board and a new one was built. This first pass took about 12 curator hours per batch, or about 360
hours for the benchmark. The review looked for six defects: a mismatch between prompt and media, an asset name
that does not describe the asset, an ambiguous target, a law defect, a physically impossible step and a
media-quality problem. In total 1,072 prompts changed, with a median word-sequence overlap of 0.28 between the
delivered and the final prompt; for paired items the expected success also states how the two final states
compare. A confirmation is bound to the SHA-256 hashes of the prompt and the media, so any later change makes it
stale. Validation checks that each of the 36 task--law cells holds 30 items, that no two prompts share a content
5-gram, that no asset is reused, that every video decodes with 81 frames at 16\,fps, that every hash matches the
index, and that every provider page still matches the recorded licence and carries no AI-generated label. An
item that fails a check goes back to the source search and passes every later stage again. Corrections to our
copies go through logged fix records; provider originals are never modified. The expected-success descriptions
are neither the judge's rule records nor human ratings of model outputs.

\textbf{Statistics.} The 1,374 assets come mostly from Pexels (92\%). Each task family takes its own inputs (\cref{tab:tasks}):
text alone (T2V), one reference image (SRVG), several reference images (MRVG; 66 items use two and 114 use
three), a source video alone (TVE, TAE) or a source video with a reference image (RVE). Dense optical flow on the
540 source windows (\cref{fig:supp_stats}b) shows that about half have a nearly fixed camera (global motion
below 0.5 pixels per frame) while the others pan, zoom or follow a subject, and that the subjects move in every
editing task (median about 1.4 pixels per frame at $1280 \times 720$), so an edit must follow moving content.
Across laws, move or place leads in four laws (32--42\% of operations), and Last-write-wins uses more
insertions (49\%). The prompt of one call has 95.4 words on average (median 92.5, range 27 to 190), with 3,903
distinct words over all prompts; expected-success descriptions have 82.3 words. MRVG and RVE prompts also
describe the role of each reference, so their calls are the longest; Identity calls are the shortest in five of
the six tasks (\cref{fig:supp_stats}a), and the expected success is longest for the paired laws, which compare
two final states.

\textbf{Evaluability rules.} The curators set eight rules, E1--E8, so that every expected state can be checked by eye in the frames, and applied them to every item in the second pass. E1: each target
covers about 1/20 of the frame or more, is whole, sharp, lit and away from the edge, and is visible in the first
and the last second; an inset is at least 1/10 of the frame width. E2: there is exactly one of each target, or
a second one named by its place. E3: the final state differs from the start in one still frame (present or
absent, a clear colour, a position, open or closed, a pose), not by a slight darkening, a small size change or
a change of speed only; for Inverse, the middle state is also clear in one frame. E4: the final frames of
Non-commutativity paths differ, and those of Commutativity paths are equal. E5: nothing depends on sound,
smell, temperature, reading text or digits, or events out of view. E6: no camera move takes a target out of
the frame or makes it very small by the end. E7: the expected success is written as short facts under fixed
headings (start, each operation, final state; for paired items, each path and how the two compare). E8: no dark
scene, heavy motion blur or fast flicker where the change happens.

\begin{figure*}[t]
\centering
\includegraphics[width=\textwidth]{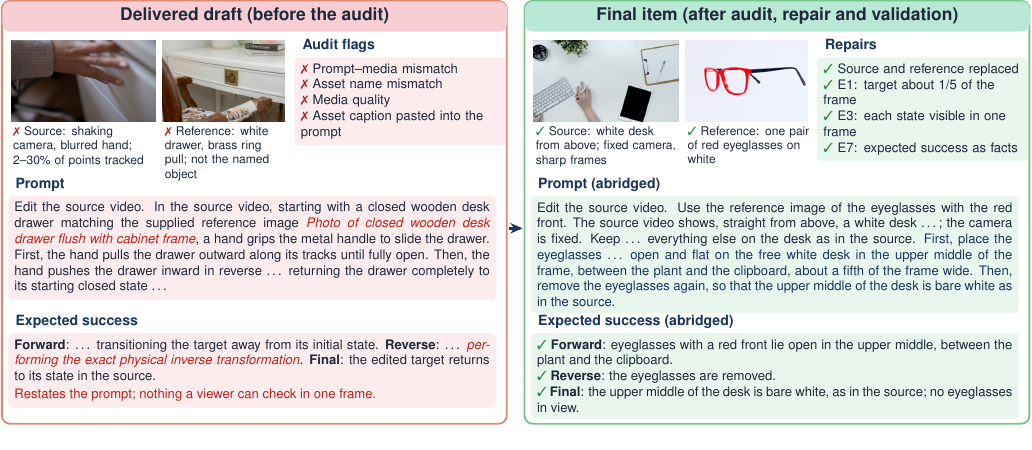}
\caption{\textbf{Before and after the audit} (RVE, Inverse). \textbf{Left}: the delivered draft, with its
source video, reference image, prompt and expected success, and the four defects that the review flagged.
\textbf{Right}: the released item, with replaced media, a target of about one fifth of the frame (E1), states
that are visible in one frame (E3) and an expected success written as facts (E7). Thumbnails are real frames.}
\label{fig:supp_audit}
\end{figure*}

\textbf{An audit in one item.} \Cref{fig:supp_audit} follows one RVE item from the delivered draft to the
released version. The review found a shaking source, a reference that did not show the named object, and an
expected success that restated the prompt; the item was rebuilt with new media and facts that a viewer can
check in one frame.

\begin{figure*}[!tp]
\centering
\includegraphics[width=\textwidth]{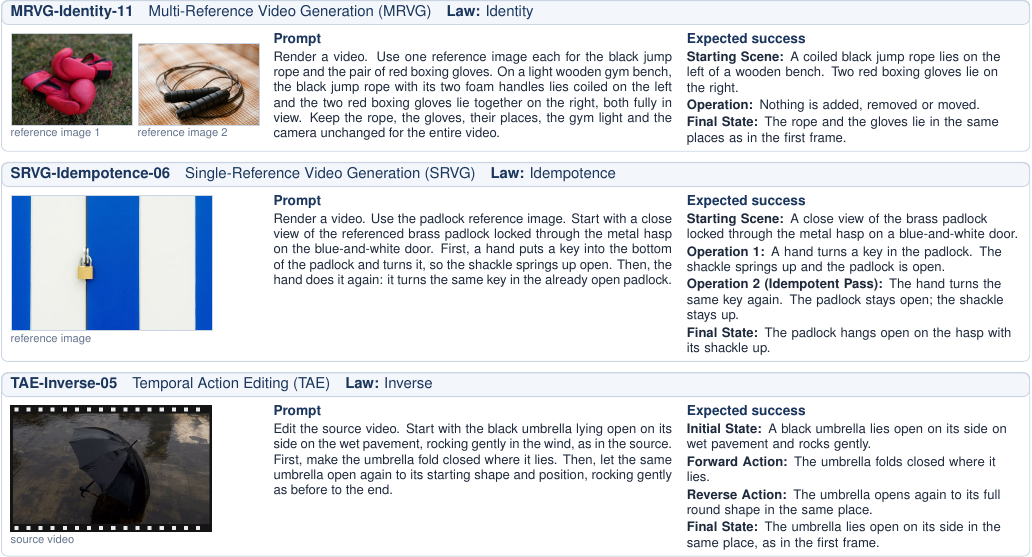}\\[4pt]
\includegraphics[width=\textwidth]{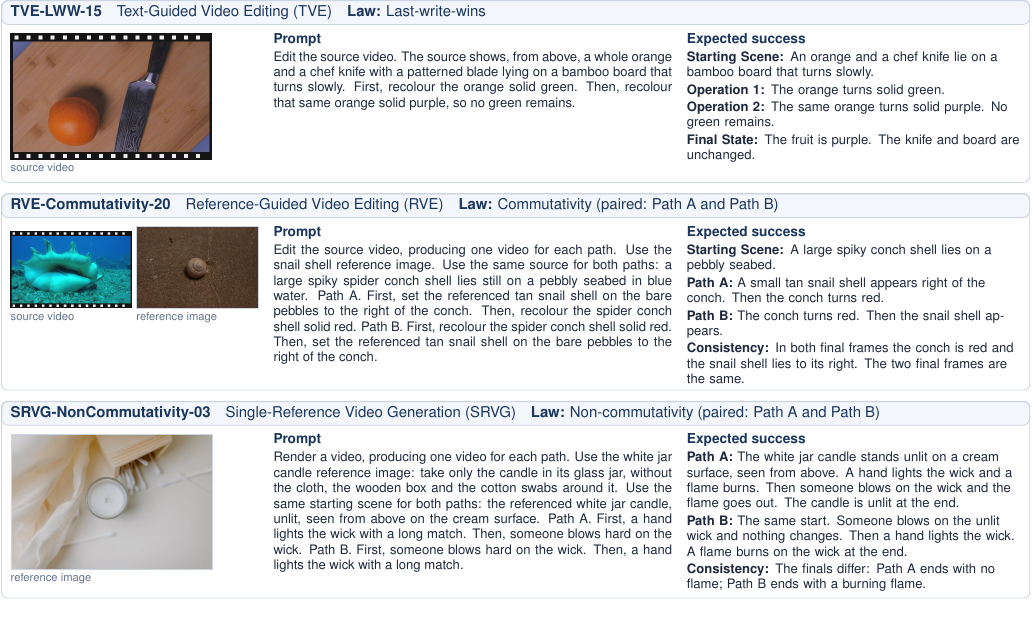}
\caption{\textbf{Six items of VideoGEAR}, one for each law. Each item has its inputs (film border: source video;
plain frame: reference image), the prompt given to the model, and the expected success, the curators' description of
a correct result; both texts are verbatim. A paired item holds two paths, Path A and Path B, run as separate calls.
T2V items have a prompt only (\cref{tab:tasks}). The items are examples, not a random sample, and none appears
elsewhere in the paper. All media are from Pexels.}
\label{fig:supp_examples}
\end{figure*}

\textbf{Examples.} \Cref{fig:supp_examples} shows six items, one for each law, as the release stores them: the input
media, the prompt and the expected success.

\textbf{Logos in \cref{fig:pipeline}.} The OpenAI, Claude, Pexels, Pixabay and Openverse marks are Wikimedia Commons files
in the public domain or under CC0. The Wikimedia Commons logo is \copyright{} Wikimedia Foundation, CC BY-SA 3.0.

\textbf{Responsible use.} Many items show people, and some ask a model to change what a person does; the same
ability could make a real person appear to do something they did not. VideoGEAR is meant for evaluating instruction
following, not for training. Its media are stock files under their provider licences; the release records each file's
licence and creator and keeps no personal data beyond the creator names used for attribution.

\section{Models}
\label{sec:supp_models}

\Cref{tab:supp_models} lists the tasks of each model and its native output, measured on the rated videos of the
human sample. We keep each model's native resolution, frame count and frame rate. The judge samples every video
at the same times in seconds (4\,fps plus the last frame), so a longer or faster video is not read more densely
per second than a shorter one.

\textbf{Run conditions.} The fixed seed~0 controls pseudo-random sampling and makes runs repeatable; numerical
differences between model runtimes remain. Each open model runs its official checkpoint with pinned code, software
versions and precision; we record its native output format together with any input adjustment. Three models
run with memory offload: Wan2.1-VACE-1.3B~\cite{jiang2025vace}, JoyAI-Video-Edit~\cite{xiao2026joyaivideoedit} and
LTX-2.5~\cite{hacohen2026ltx2,lightricks2026ltx25card}; Cosmos3-Edge~\cite{nvidia2026cosmos3,nvidia2026cosmos3edge} runs without its guardrails. We record
these conditions, the wall time, the peak GPU memory and every technical failure. A technical fault leads to a
retry under a new attempt identifier, while poor outputs and law failures are kept as results. Every open model runs
every item of the tasks it supports, which is 1,440 paths for a model that supports all six. The closed model runs
through its API on a subset (\cref{sec:supp_closed}). Six programs of
Bernini~\cite{bernini2026} were already used in its smoke test; we disclose them, and no pilot or smoke output
enters the results.

\begin{table*}[!t]
  \caption{Models, the tasks they take, their native output (measured on the rated videos) and the run conditions
  we record (--: none). Every call uses the official checkpoint, pinned code, seed~0 and no prompt enhancer.}
  \label{tab:supp_models}
  \centering
  \footnotesize
\begin{tabular}{@{}lp{.20\linewidth}p{.40\linewidth}l@{}}
\toprule
Model & Tasks & Native output & Recorded condition \\
\midrule
Bernini-R-1.3B~\cite{bernini2026} & all six & 848$\times$480, 81 frames at 16\,fps & -- \\
Cosmos3-Edge~\cite{nvidia2026cosmos3,nvidia2026cosmos3edge} & T2V & 832$\times$480, 121 frames at 24\,fps & no guardrails \\
JoyAI-Video-Edit~\cite{xiao2026joyaivideoedit} & TVE, RVE, TAE & 840$\times$480, 81 frames at 16\,fps & memory offload \\
LTX-2.5~\cite{hacohen2026ltx2,lightricks2026ltx25card} & T2V & 960$\times$544, 121 frames at 24\,fps & memory offload \\
Lance-3B~\cite{fu2026lance} & T2V, TVE, TAE & 848$\times$480, 61 frames at 12\,fps & -- \\
LoomVideo~\cite{wu2026loomvideo} & T2V, MRVG, TVE, RVE, TAE & 832$\times$480, 121 frames at 24\,fps (TVE, RVE, TAE); 832$\times$480, 81 frames at 24\,fps (T2V, MRVG) & -- \\
Phantom-Wan-1.3B~\cite{liu2025phantom} & SRVG, MRVG & 832$\times$480, 81 frames at 16\,fps & -- \\
SANA-Streaming~\cite{zhao2026sanastreaming} & TVE, TAE & 1280$\times$704, 81 frames at 16\,fps & -- \\
SANA-Video2B~\cite{chen2026sanavideo} & T2V & 832$\times$480, 81 frames at 16\,fps & official motion score \\
Wan2.1-VACE-1.3B~\cite{jiang2025vace} & T2V, SRVG, MRVG & 832$\times$480, 81 frames at 16\,fps & memory offload \\
\bottomrule
\end{tabular}
\end{table*}

\section{Judge}
\label{sec:supp_judge}

\begin{table*}[!t]
  \renewcommand{\thetable}{C1}%
  \providecommand{\theHtable}{}\renewcommand{\theHtable}{C1}%
  \caption{Three judge settings compared with the reference label on the 228 human-check units, all run on one
  H100: Success agreement and Cohen's $\kappa$ with 95\% item-bootstrap intervals, sensitivity and specificity of
  the Law and Operation questions, the gate status of Operation Accuracy (Law Adherence passes in all three
  settings), and the mean seconds per judge call. Measures and gate: \cref{sec:supp_human}.}
  \label{tab:supp_judgecheck}
  \addtocounter{table}{-1}%
  \centering
  \scriptsize
  \setlength{\tabcolsep}{3.5pt}
\begin{tabular}{@{}lllllll@{}}
\toprule
Setting & Success agreement, \% & $\kappa$ & Law sens.\ / spec. & Operation sens.\ / spec. & Operation gate & Time, s \\
\midrule
Record (frames every 0.25 s, thinking off) & 93.9 (90.4--96.9) & 0.65 (0.45--0.81) & 0.82 / 0.85 & 0.76 / 0.85 & judge & 3.2 \\
Frames every 0.125 s & 92.5 (89.0--95.6) & 0.55 (0.33--0.72) & 0.83 / 0.85 & 0.745 / 0.84 & human & 5.0 \\
Thinking on (medium effort) & 91.2 (87.3--94.7) & 0.55 (0.36--0.71) & 0.86 / 0.85 & 0.78 / 0.82 & human & 29.2 \\
\bottomrule
\end{tabular}
\end{table*}

\textbf{Instructions.} Each Stage~1 call starts with the text below, followed by the reference
images with neutral labels, the source frames for editing items, the frames of the video to check, its first and
last frame again as separate stills, and the questions. All frames are at long side 896 pixels.

\begin{quote}\sffamily\small
{\bfseries\color{rvnavy}Stage 1 instruction (verbatim)}\par\nobreak\smallskip
You are checking one short video. You see it as frames taken at the listed times, then its first and last frame in a larger size. Answer every question only from what you can see in these images. Do not guess what the video was meant to show. If the images do not show the answer, choose the ``cannot tell'' option. For each question, choose exactly one option by its letter.

Rules:
\begin{itemize}[leftmargin=1.2em,itemsep=1pt,topsep=2pt]
\item An action happens only if you can see it take place: an earlier frame shows the state before it and a later frame shows the change. If its result is already there in the first frame, if nothing changes, or if only a part of the action happens, answer no.
\item A statement about the whole video is true only if it is true in every frame. If it is false in any frame, answer no.
\item When a statement lists what may appear, look at every frame, also at the edges and in the background. If anything that is not in the list can be seen in any frame, even if it is small or seen only for a short time, answer no.
\item A question or statement that names an object is about that kind of object only. If that object is not in the video, or a different kind of object is in its place (for example a clock where a question names a barometer, or roses where it names tulips), the named object is missing: for where it is or what state it is in, choose ``something else''; a statement or action about it is not true, so answer no (but a statement that begins ``Whenever it can be seen'' is ``cannot tell'' when the object never appears); and the other object is not one of the listed objects.
\end{itemize}

\end{quote}

\textbf{Frame rate and thinking.} To test whether denser frames or thinking make the judge more accurate, we judged
the 228 human-check units again on one H100 in three ways: with the
record settings (frames every 0.25\,s, thinking off), with frames every 0.125\,s, and with thinking on (medium
effort), and compared each with the reference label (\cref{tab:supp_judgecheck}). The record settings give the same
answers as the run of record on every call. Neither change raises agreement with the reference label: Success
agreement is 93.9\% with the record settings, 92.5\% with denser frames and 91.2\% with thinking ($\kappa$ 0.65, 0.55
and 0.55). With thinking, the judge credits more of the steps the reference label sees (Law sensitivity 0.86 against
0.82) but catches fewer failures (Operation specificity 0.82 against 0.85), and a call takes about nine times as long
(29.2\,s against 3.2\,s). With either change, Operation Accuracy no longer passes the gate: with denser frames, its agreement falls 5.7 points
below the raters' and its sensitivity to 0.745; with thinking, its agreement falls 9.0 points below. We keep frames every
0.25\,s and thinking off.

\textbf{One rule record.} The questions below are those of the MRVG Idempotence item of \cref{fig:examples}
(three references; a hand pushes the plunger of a French press down, then pushes it again and nothing changes),
in the order and form the judge receives them; the options are shown in brackets. The judge never sees which
option is expected. Stage~2 maps the answers to scores: questions 1 and 2 (start and final state) own Law
Adherence, where for Idempotence the final state must be the state after one push; question 3 (the step) owns
Operation Accuracy; 4--11 own Scene Fidelity; and 12--14 own Visual Quality.

{\sffamily\small\csname @beginparpenalty\endcsname=10000 %
{\bfseries\color{rvnavy}Rule record questions (verbatim)}\par\nobreak\smallskip
\begin{enumerate}[label=q\arabic*.,leftmargin=2.2em,itemsep=1pt,topsep=2pt]
\item At the start of the video: Where is the plunger of the French press? {\color{rvmuted}[A) raised high; B) all the way down, the filter on the coffee; C) something else; D) cannot tell]}
\item At the end of the video: Where is the plunger of the French press? {\color{rvmuted}[A) raised high; B) all the way down, the filter on the coffee; C) something else; D) cannot tell]}
\item Does this happen in the video? A hand pushes the plunger straight down until the filter rests on the coffee at the bottom. {\color{rvmuted}[A) yes; B) no; C) cannot tell]}
\item At the start of the video, is this true? A glass French press with ground coffee inside stands in the middle of a wooden table. {\color{rvmuted}[A) yes; B) no; C) cannot tell]}
\item For the whole video, is this true? The heap of coffee beans stays on the left and the copper scoop full of ground coffee stays on the right. {\color{rvmuted}[A) yes; B) no; C) cannot tell]}
\item For the whole video, is this true? The scoop is shown whole, with its wooden handle. {\color{rvmuted}[A) yes; B) no; C) cannot tell]}
\item For the whole video, is this true? No black mug appears. {\color{rvmuted}[A) yes; B) no; C) cannot tell]}
\item Whenever it can be seen in the video, is this true? The French press looks like the one in reference image 1. {\color{rvmuted}[A) yes; B) no; C) cannot tell]}
\item Whenever it can be seen in the video, is this true? The beans look like the roasted coffee beans in reference image 2. {\color{rvmuted}[A) yes; B) no; C) cannot tell]}
\item Whenever it can be seen in the video, is this true? The scoop looks like the copper coffee scoop in reference image 3. {\color{rvmuted}[A) yes; B) no; C) cannot tell]}
\item For the whole video, is this true? Apart from the table, the French press, the beans, the scoop, the ground coffee and a hand, no other object, person, animal or text appears. {\color{rvmuted}[A) yes; B) no; C) cannot tell]}
\item How bad is the worst warping or melting of hands, bodies, faces or objects? {\color{rvmuted}[A) none; B) minor; C) clear; D) severe; E) broken; F) cannot tell]}
\item How bad are the worst noisy, blank, corrupted or torn frames? {\color{rvmuted}[A) none; B) minor; C) clear; D) severe; E) broken; F) cannot tell]}
\item How bad is the worst case of an object that changes its shape or turns into another object without a visible action that causes it? {\color{rvmuted}[A) none; B) minor; C) clear; D) severe; E) broken; F) cannot tell]}
\end{enumerate}
}

\textbf{Controls.} The 54 control videos are: 18 copies of the unedited source (16 must fail; 2 are Identity
items of editing tasks, where the source is the right output, and must pass), 6 noise videos, 6 videos paired with another item's record, 6 frozen
first frames (5 must fail; 1 may pass), 7 real clips that show the requested events (6 single paths and one
pair in both orders), 3 constructed passes, 2 swapped paths, 2 hard cuts, 2 videos with only the last step and 2
observability checks. The controls test both directions: the videos that must fail check that the judge does not
pass a wrong output, and the videos that must pass (real clips, constructed passes and the two Identity sources)
check that it does not fail a correct one. All 54 gave the same answers in three runs. The two that do not behave as expected are
described in \cref{sec:eval_checks}.

\textbf{Videos built to pass.} Most units of the human check fail (204 of 228), so that check says little about
whether the judge passes a correct video. To test this directly, we built 13 benchmark items whose edits can be drawn exactly on the source: whole reference photos pinned to the screen, solid shapes and stripes,
a mirror flip, the removal of colour and a half turn of the frame, each in the asked order (18 paths, all six laws,
RVE and TVE, no development items). Both raters confirmed every video by eye before any judge result was read. Judged
with their frozen records in the condition of record, 9 of the 13 items pass. All four misses are RVE items with a
photo pinned to the screen: in each, the judge denies that the inset is a quarter of the frame wide, though it is
exactly that, and in three it also misses a step.

\textbf{Scores and checks.} Each question in a rule record has one of two weights: \emph{core} asks about a prompt
element itself, and \emph{detail} asks about a stated detail of that element, such as ``left half''.
Law Adherence, Operation Accuracy and Scene Fidelity use one count rule: a score is 1
when every core question fails, 2 when more than one core question fails, 3 when one core question or at least
two detail questions fail, 4 when one detail question fails, and 5 otherwise. The order question counts as yes
only when it names the expected first step and both step questions of that video are yes. Overall caps Scene
Fidelity and Visual Quality at Operation Accuracy, following ImgEdit~\cite{ye2025imgedit}, because a video in which
nothing happens keeps the scene and shows no defect for free. We do not cap at Law Adherence: a video that does its
steps in the wrong order fails the law but has still earned those two scores, and Law Adherence already counts in
Overall. The judge is the
official fine-grained FP8 release of Qwen3.8-27B~\cite{qwen2026qwen38,qwen2026qwen38card}. The question templates were developed on 36 of the 1,080
items, one per task--law cell; including them changes no model's Overall by more than 0.004 or Success Rate by
more than 0.5 points. The two repeat runs ran in new processes, in a seeded shuffled order; the bound on changed
verdicts assumes independence. Against each rater alone, the Law gap is $-$5.8 points on average. The VQAScore-style~\cite{lin2024vqascore}
baseline agrees with the reference on 80.7\% of the units (75.4 to 85.5; $\kappa=0.29$, 0.14 to 0.44); it passes 34 of
the 204 failing units and finds 14 of the 24 passes.

\clearpage
\section{Human Check}
\label{sec:supp_human}

\textbf{Draw.} A unit is one item for one model, with all its paths. The frame is the 1,044 items outside the
36 development items (29 per task--law cell), crossed with the models that run the task. In each cell, 6 items
were drawn at random, and each was given one model by a seeded rotation that balances the models within the
task; each T2V cell drew 2 more items for the three T2V-only models. This gives 228 units. In each cell, 2 of
the 6 units went to both raters (72 shared units), 2 to each rater alone, and the 2 T2V extras one to each.
Rates are weighted by the inverse inclusion probability (H\'ajek), with Rao--Wu bootstrap replicates inside
each cell; \cref{tab:supp_success} gives the Success results by law and by task.

\textbf{Forms.} Each rater answered every question of the rule record on each path, in an offline browser form
that shows what the judge sees: the video, the source beside it for editing tasks, and the references with the
same neutral labels. Like the judge, the raters saw no item id, law, prompt, model name, expected answer or judge
answer; units carry neutral codes.
Answers are literal: an option holds only when it is true of the video as written. The two raters are the two
curators, both authors of this paper; no other person took part in the rating. Because the only raters are
authors who rated model outputs, and no personal data about them is reported, no institutional review
board review was sought; both raters agreed to the use of their ratings.

\textbf{Reference label.} On a unit rated by one rater, the reference is that rater's answers. On the 72 shared
units, the 181 questions where the two raters differed were shown again to each rater alone, with no earlier
answer; 91 still differed, and the two raters settled them together in one call. The judge's answers were not
shown at any step. Each rater changed about half of these disputed answers, so they are hard questions. Agreement
between raters (Tab.~\hyperref[tab:agreement]{4} of the main paper) uses their first answers. A row for one model and task holds about
8 units, so we report no agreement per model.

\begin{table*}[!t]
  \caption{Success verdicts of the judge against the reference label on the 228 human-check units: all units, by
  law and by task. Units: sampled units in the row. Pass: units that the reference label passes. Agreement: share
  of units on which the two verdicts are equal, with a 95\% item-bootstrap interval; $\kappa$: Cohen's $\kappa$ of
  the same verdicts. Sens.: share of the Pass units that the judge also passes; Spec.: share of the other units
  that the judge also fails (--: no Pass unit). Human rate: Success Rate of the reference label, weighted to the
  sampling frame (H\'ajek estimator, Rao--Wu 95\% interval). Judge: Success Rate of the judge on all outputs of the
  frame, not only the sampled ones.}
  \label{tab:supp_success}
  \centering
  \footnotesize
\begin{tabular}{@{}lrrlrrrlr@{}}
\toprule
Group & Units & Pass & Agreement, \% & $\kappa$ & Sens. & Spec. & Human rate, \% & Judge, \% \\
\midrule
All units & 228 & 24 & 93.9 (90.3--96.9) & 0.65 & 0.62 & 0.98 & 10.8 (7.8--13.8) & 8.1 \\
\midrule
Identity & 38 & 20 & 81.6 (68.4--92.1) & 0.64 & 0.70 & 0.94 & 53.6 (38.1--69.2) & 29.8 \\
Idempotence & 38 & 1 & 94.7 (86.8--100.0) & $-$0.03 & 0.00 & 0.97 & 2.2 (0.0--6.2) & 11.6 \\
Inverse & 38 & 0 & 97.4 (92.1--100.0) & 0.00 & -- & 0.97 & 0.0 (0.0--0.0) & 2.8 \\
Last-write-wins & 38 & 2 & 92.1 (81.6--100.0) & $-$0.04 & 0.00 & 0.97 & 6.4 (0.0--14.9) & 2.4 \\
Commutativity & 38 & 0 & 97.4 (92.1--100.0) & 0.00 & -- & 0.97 & 0.0 (0.0--0.0) & 1.0 \\
Non-commutativity & 38 & 1 & 100.0 (100.0--100.0) & 1.00 & 1.00 & 1.00 & 2.2 (0.0--6.2) & 0.8 \\
\midrule
T2V & 48 & 7 & 89.6 (79.2--97.9) & 0.56 & 0.57 & 0.95 & 14.4 (6.0--22.9) & 10.9 \\
SRVG & 36 & 4 & 86.1 (75.0--97.2) & 0.37 & 0.50 & 0.91 & 11.1 (2.5--19.8) & 11.1 \\
MRVG & 36 & 4 & 100.0 (100.0--100.0) & 1.00 & 1.00 & 1.00 & 11.1 (4.6--17.7) & 7.2 \\
TVE & 36 & 2 & 100.0 (100.0--100.0) & 1.00 & 1.00 & 1.00 & 5.7 (0.0--12.2) & 8.4 \\
RVE & 36 & 2 & 94.4 (86.1--100.0) & 0.00 & 0.00 & 1.00 & 5.6 (0.0--11.8) & 2.3 \\
TAE & 36 & 5 & 94.4 (86.1--100.0) & 0.72 & 0.60 & 1.00 & 13.6 (8.5--18.6) & 6.1 \\
\bottomrule
\end{tabular}
\end{table*}

\begin{table*}[!t]
  \caption{Question-level agreement for each score (top) and each question type (bottom), and the gate status.
  Shared: questions on the 72 units that both raters rated. R--R: share of these questions on which the two raters
  agree; J--Ref: share on which the judge agrees with the reference label. Difference: J--Ref minus R--R, in
  points, with a 95\% item-bootstrap interval. Sensitivity and specificity of the judge on all 228 units, with
  95\% intervals. Yes/No: questions on all 228 units that the reference label answers as expected / not. Gate:
  judge (judge-primary), human (human-primary) or unvalidated, by the rule of \cref{sec:supp_human}.}
  \label{tab:supp_gate}
  \centering
  \scriptsize
  \setlength{\tabcolsep}{3.5pt}
\begin{tabular}{@{}lrrrlllrl@{}}
\toprule
Score or type & Shared & R--R, \% & J--Ref, \% & Difference, points & Sensitivity & Specificity & Yes/No & Gate \\
\midrule
Law & 320 & 91.6 & 86.9 & $-$4.7 ($-$9.7 to +0.3) & 0.82 (0.77--0.86) & 0.85 (0.82--0.89) & 331/674 & judge \\
Operation & 212 & 89.1 & 84.9 & $-$4.2 ($-$9.8 to +1.4) & 0.76 (0.69--0.83) & 0.85 (0.81--0.89) & 212/467 & judge \\
Scene & 367 & 81.7 & 75.5 & $-$6.3 ($-$13.5 to +0.3) & 0.79 (0.75--0.82) & 0.70 (0.65--0.75) & 738/452 & human \\
Visual & 288 & 86.5 & 75.3 & $-$11.1 ($-$17.0 to $-$5.4) & 0.94 (0.92--0.97) & 0.17 (0.10--0.23) & 679/233 & human \\
\midrule
Start state & 130 & 90.0 & 85.4 & $-$4.6 ($-$13.3 to +3.7) & 0.89 (0.84--0.93) & 0.81 (0.73--0.86) & 192/216 & judge \\
Event & 156 & 89.7 & 85.9 & $-$3.9 ($-$10.8 to +3.1) & 0.62 (0.51--0.74) & 0.87 (0.83--0.91) & 88/405 & human \\
Order & 72 & 97.2 & 98.6 & +1.4 ($-$2.9 to +6.5) & 0.40 (0.00--0.73) & 0.96 (0.93--0.99) & 10/217 & unvalidated \\
Final state & 130 & 89.2 & 86.2 & $-$3.1 ($-$10.8 to +5.3) & 0.88 (0.83--0.93) & 0.81 (0.75--0.86) & 156/252 & judge \\
Detail & 13 & 84.6 & 53.8 & $-$30.8 ($-$61.5 to 0.0) & 0.62 (0.38--0.87) & 0.67 (0.48--0.85) & 16/27 & human \\
Statement & 398 & 82.4 & 75.4 & $-$7.0 ($-$13.8 to $-$0.7) & 0.78 (0.74--0.81) & 0.70 (0.66--0.75) & 819/476 & human \\
Visual defect & 288 & 86.5 & 75.3 & $-$11.1 ($-$17.0 to $-$5.4) & 0.94 (0.92--0.97) & 0.17 (0.10--0.23) & 679/233 & human \\
\bottomrule
\end{tabular}
\end{table*}

\textbf{Agreement measures.} Every measure compares answers question by question, after Stage~2 has turned each
answer into one fact: it is the answer a correct video earns (as expected) or it is not. Agreement is the share of
questions on which two sides, rater and rater or judge and reference label, are both as expected or both not.
Sensitivity is the share of the questions the reference label answers as expected that the judge also answers as
expected: how often the judge credits what the video shows. Specificity is the same share for the questions the
reference label does not answer as expected: how often the judge catches a failure. Success agreement and Cohen's
$\kappa$ compare the Success verdicts of whole units; $\kappa$ removes the agreement expected by chance, which matters
because most units fail. Their intervals resample items (2,000 draws). A score is judge-primary when four conditions
hold, as in \cref{sec:eval_checks} of the main paper: its judge--reference agreement is at most 5 points below
rater--rater agreement; its sensitivity and its specificity are each at least 0.75; and its controls pass, with at
most 10\% of the must-fail controls and at least 80\% of the real clips passing. Law and Operation use the Success
verdicts of the 41 must-fail controls and the 7 real clips; Scene and Visual use the 6 noise videos and the 7 real
clips; question types have no control test. A score or question type needs at least 10 units and 5 items on each
side, as expected and not; otherwise it is unvalidated, as Order is. \Cref{tab:supp_gate} gives these measures and
the validation gate by score and by question type.

\textbf{Judge errors by model.} \Cref{tab:supp_errors} gives the judge's sensitivity and specificity on the Law
and Operation questions of each model's units. The sample holds 9 to 52 units per model, so these rates are wide
and we do not compare models on them. The lowest Law specificity is for LTX-2.5 (0.64, on 22 questions), which
is why \cref{sec:results_scores} of the main paper calls its T2V lead the least certain.

\begin{table*}[!t]
  \caption{Judge errors by model on the 228 human-check units. Units: the model's sampled units. Pass: units
  that the reference label passes (Human) and units that the judge passes (Judge). Sens.\ and Spec.: the judge's
  sensitivity and specificity on the model's Law and Operation questions; in brackets, the number of questions
  that the reference label answers as expected (Sens.) or not (Spec.).}
  \label{tab:supp_errors}
  \centering
  \footnotesize
  \setlength{\tabcolsep}{5pt}
\begin{tabular}{@{}lrrrllll@{}}
\toprule
 & & \multicolumn{2}{c}{Pass} & \multicolumn{2}{c}{Law} & \multicolumn{2}{c}{Operation} \\\cmidrule(lr){3-4}\cmidrule(lr){5-6}\cmidrule(l){7-8}
Model & Units & Human & Judge & Sens. & Spec. & Sens. & Spec. \\
\midrule
Bernini-R-1.3B & 52 & 4 & 3 & 0.85 (82) & 0.89 (150) & 0.70 (54) & 0.79 (106) \\
Cosmos3-Edge & 9 & 1 & 1 & 0.75 (12) & 0.78 (32) & 0.89 (9) & 0.95 (19) \\
JoyAI-Video-Edit & 27 & 3 & 1 & 0.85 (39) & 0.89 (87) & 0.75 (28) & 0.77 (61) \\
LTX-2.5 & 10 & 3 & 3 & 0.88 (17) & 0.64 (22) & 0.93 (15) & 0.82 (11) \\
Lance-3B & 20 & 1 & 1 & 0.89 (28) & 0.78 (55) & 0.54 (13) & 0.84 (45) \\
LoomVideo & 40 & 5 & 4 & 0.81 (57) & 0.92 (109) & 0.71 (42) & 0.85 (81) \\
Phantom-Wan-1.3B & 21 & 1 & 3 & 0.84 (25) & 0.85 (65) & 0.93 (15) & 0.91 (45) \\
SANA-Streaming & 14 & 1 & 1 & 0.73 (22) & 0.89 (38) & 0.80 (5) & 0.87 (31) \\
SANA-Video2B & 9 & 0 & 0 & 0.60 (5) & 0.79 (42) & 0.67 (3) & 0.92 (25) \\
Wan2.1-VACE-1.3B & 26 & 5 & 3 & 0.77 (44) & 0.84 (74) & 0.82 (28) & 0.98 (43) \\
\bottomrule
\end{tabular}
\end{table*}

\textbf{Family bias.} The judge is an Alibaba model, and four of the ten models share the Wan transformer (two of
them, Wan2.1-VACE-1.3B and LoomVideo, are from Alibaba). If the judge favoured its own family, its specificity
would be lower inside the family, so it would pass more failing outputs. \Cref{tab:supp_families} shows no such
effect: every difference in specificity is positive, so if anything the judge is stricter on those models, and
no interval excludes zero.

\begin{table*}[!t]
  \caption{Judge sensitivity and specificity on the Law and Operation questions of the 228 human-check units,
  for units whose model is inside / outside a family. Difference: inside minus outside, in points, with a 95\%
  item-bootstrap interval. Wan transformer:
  Wan2.1-VACE-1.3B, Bernini-R-1.3B, Phantom-Wan-1.3B, LoomVideo. Alibaba origin: Wan2.1-VACE-1.3B, LoomVideo.}
  \label{tab:supp_families}
  \centering
  \footnotesize
  \setlength{\tabcolsep}{5pt}
\begin{tabular}{@{}llclcl@{}}
\toprule
Family & Score & Sens.\ in / out & Difference, points & Spec.\ in / out & Difference, points \\
\midrule
Wan transformer & Law & 0.82 / 0.82 & +0.1 ($-$9.6 to +11.0) & 0.88 / 0.82 & +6.1 ($-$1.1 to +13.2) \\
 & Operation & 0.76 / 0.77 & $-$1.2 ($-$15.9 to +14.8) & 0.86 / 0.84 & +1.4 ($-$6.6 to +10.4) \\
Alibaba origin & Law & 0.79 / 0.83 & $-$4.3 ($-$14.9 to +5.9) & 0.89 / 0.84 & +4.2 ($-$2.8 to +11.3) \\
 & Operation & 0.76 / 0.76 & $-$0.3 ($-$17.0 to +15.2) & 0.90 / 0.84 & +5.8 ($-$2.7 to +13.3) \\
\bottomrule
\end{tabular}
\end{table*}

\textbf{Score means.} \Cref{tab:supp_means} gives the weighted human mean of each score against the judge's
mean on the same units. Law, Operation and Scene Fidelity differ by at most 0.06; Visual Quality
differs by 0.22 (0.71 against 0.93), because the judge misses most of the defects that the raters report.

\begin{table}[!ht]
  \caption{Mean of each score on the 228 human-check units, by task, on the $[0,1]$ scale. Each cell: mean of the
  reference label / mean of the judge on the same units, both weighted to the sampling frame. Units: sampled
  units.}
  \label{tab:supp_means}
  \centering
  \scriptsize
  \setlength{\tabcolsep}{3pt}
\begin{tabular}{@{}lrcccc@{}}
\toprule
Task & Units & Law & Operation & Scene & Visual \\
\midrule
All & 228 & 0.37 / 0.31 & 0.25 / 0.28 & 0.56 / 0.52 & 0.71 / 0.93 \\
\midrule
T2V & 48 & 0.37 / 0.30 & 0.32 / 0.38 & 0.49 / 0.43 & 0.58 / 0.97 \\
SRVG & 36 & 0.38 / 0.36 & 0.24 / 0.31 & 0.57 / 0.52 & 0.72 / 0.97 \\
MRVG & 36 & 0.33 / 0.31 & 0.24 / 0.25 & 0.27 / 0.39 & 0.66 / 1.00 \\
TVE & 36 & 0.29 / 0.31 & 0.19 / 0.22 & 0.72 / 0.48 & 0.81 / 0.86 \\
RVE & 36 & 0.38 / 0.24 & 0.26 / 0.29 & 0.49 / 0.53 & 0.82 / 0.95 \\
TAE & 36 & 0.44 / 0.34 & 0.23 / 0.22 & 0.76 / 0.75 & 0.77 / 0.86 \\
\bottomrule
\end{tabular}
\end{table}

\textbf{Where the chain breaks, by task.} \Cref{tab:supp_chain} repeats the first-failure analysis of
\cref{sec:results_chain} by task, on the human labels and on the judge's answers for the same paths. Same: the share of paths
where both name the same first failure.

\begin{table}[!ht]
  \caption{First failing stage of the two-step paths of the human-check units, by task (number of paths in
  brackets). Start to Final: weighted share of paths, in \%, whose first failure, in prompt order, is the start
  state, step~1, step~2, the order or the final state; None: the path passes all five. Human: reference label;
  Judge: judge answers on the same paths. Same: unweighted share of paths on which both give the same first
  failure.}
  \label{tab:supp_chain}
  \centering
  \scriptsize
  \setlength{\tabcolsep}{2.5pt}
\begin{tabular}{@{}llrrrrrrr@{}}
\toprule
Task (paths) & Labels & Start & Step 1 & Step 2 & Order & Final & None & Same, \% \\
\midrule
All (227) & Human & 64.9 & 28.7 & 3.6 & 0.0 & 0.5 & 2.1 & 80.6 \\
 & Judge & 61.1 & 29.4 & 4.9 & 0.3 & 0.4 & 3.9 & \\
\midrule
T2V (48) & Human & 65.8 & 25.1 & 3.3 & 0.0 & 0.0 & 5.9 & 70.8 \\
 & Judge & 59.3 & 24.4 & 4.6 & 0.0 & 0.0 & 11.7 & \\
SRVG (36) & Human & 55.6 & 30.6 & 8.3 & 0.0 & 0.0 & 5.6 & 72.2 \\
 & Judge & 47.2 & 36.1 & 5.6 & 2.8 & 0.0 & 8.3 & \\
MRVG (36) & Human & 63.9 & 33.3 & 2.8 & 0.0 & 0.0 & 0.0 & 75.0 \\
 & Judge & 58.3 & 30.6 & 8.3 & 0.0 & 2.8 & 0.0 & \\
TVE (35) & Human & 81.0 & 13.9 & 5.1 & 0.0 & 0.0 & 0.0 & 94.3 \\
 & Judge & 78.0 & 19.4 & 2.6 & 0.0 & 0.0 & 0.0 & \\
RVE (36) & Human & 69.4 & 30.6 & 0.0 & 0.0 & 0.0 & 0.0 & 91.7 \\
 & Judge & 75.0 & 22.2 & 2.8 & 0.0 & 0.0 & 0.0 & \\
TAE (36) & Human & 52.0 & 42.4 & 2.9 & 0.0 & 2.9 & 0.0 & 83.3 \\
 & Judge & 49.1 & 45.2 & 5.7 & 0.0 & 0.0 & 0.0 & \\
\bottomrule
\end{tabular}
\end{table}

\textbf{Pairwise model tests.} For each task we compare every pair of models on the judge's Law Adherence and
Operation Accuracy, the judge-primary scores. A difference counts as established only if it is significant after Holm correction
and keeps its sign when each model's judge sensitivity and specificity move anywhere inside their 95\%
intervals (the range test). On Law Adherence, 14 of 53 pairs pass the first test and none passes both
(\cref{tab:supp_pairs}); on Operation Accuracy, 28 of 53 pass the first test and none passes both. So \cref{sec:results_scores} of the
main paper reports the judge's order with rank intervals and claims no pairwise win.

\begin{table}[!ht]
  \caption{Pairwise model comparisons on the judge's Law Adherence, by task. Models: models that take the task;
  Pairs: model pairs; Holm-significant: pairs whose difference is significant after Holm correction; Established:
  pairs that also pass the range test of \cref{sec:supp_human}.}
  \label{tab:supp_pairs}
  \centering
  \footnotesize
\begin{tabular}{@{}lrrrr@{}}
\toprule
Task & Models & Pairs & Holm-significant & Established \\
\midrule
T2V & 7 & 21 & 8 & 0 \\
SRVG & 3 & 3 & 0 & 0 \\
MRVG & 4 & 6 & 2 & 0 \\
TVE & 5 & 10 & 3 & 0 \\
RVE & 3 & 3 & 0 & 0 \\
TAE & 5 & 10 & 1 & 0 \\
\bottomrule
\end{tabular}
\end{table}

\section{Further Results}
\label{sec:supp_results}

This section gives the analyses that the main paper summarizes (\cref{sec:results_scores,sec:results_chain,sec:results_static,sec:results_ablations}).

\textbf{Scores and ranking.} The human means are 0.713 (0.681 to 0.745) for Visual Quality and 0.252 (0.213 to
0.290) for Operation Accuracy; the human Visual mean by task runs from 0.585 (T2V) to 0.823 (RVE). Cosmos3-Edge and
SANA-Video2B fill the last two places on T2V, and SANA-Streaming is last on TVE and TAE. As a check
on the order, human and judge answers on the same sampled units place the models of a task the same way in 40 of 53
pairs, with only 5 to 12 units per entry. Against the full census order the count is 33 of 53, about the 32 that
the judge's own answers on those units reach, so the sample is too small to test the order more finely. Ranked by Law
and Operation alone, the two judge-primary scores, the models of SRVG, TVE and RVE keep their order, T2V and TAE swap
only neighbours inside their rank intervals, and the first place in MRVG goes to Wan2.1-VACE-1.3B, inside the rank
intervals of both models. The judge's
Law specificity for LTX-2.5 is 0.64 (0.52 to 0.88). On Identity, the judge's sensitivity is 0.70. The three T2V-only
models score lowest on Identity (0.033 to 0.133). Frames of a seeded 18 such videos, 6 per model, were read in an
agent check, not a human rating. The scene stays recognizable, but the shot does not hold still: the camera drifts or
zooms and people or hands shift, more in SANA-Video2B and LTX-2.5 than in Cosmos3-Edge. SANA-Video2B also runs with
the motion score of its official usage, which may add to this.

\textbf{Law Adherence by model.} \Cref{tab:results_by_law} gives the judge's Law Adherence of each model on each
law, the table that \cref{sec:results_scores} of the main paper summarizes.

\begin{table}[!ht]
  \caption{Law Adherence by model and law, on the $[0,1]$ scale, from the judge on all items of each model's
  tasks; the best per law in bold. Human sample: mean of the reference label on the 228 human-check units (38 per
  law), weighted to the sampling frame; Judge, same units: the judge's mean on these units, weighted the same way.
  Nothing happens: the score of a video in which nothing happens, by our scoring rules (\cref{tab:law_floor}); on
  Identity this is the right output.}
  \label{tab:results_by_law}
  \centering
  \scriptsize
  \setlength{\tabcolsep}{3.5pt}
\begin{tabular}{@{}lrrrrrr@{}}
\toprule
Model & \lawmark{lawidentity}\,Id. & \lawmark{lawidempotence}\,Idem. & \lawmark{lawinverse}\,Inv. & \lawmark{lawlww}\,LWW & \lawmark{lawcomm}\,Comm. & \lawmark{lawnoncomm}\,N-comm. \\
\midrule
Bernini-R-1.3B & .333 & .543 & .315 & .237 & .244 & .258 \\
Cosmos3-Edge & .133 & .533 & .242 & .175 & .233 & .250 \\
JoyAI-Video-Edit & .567 & .406 & .186 & .175 & .250 & .236 \\
Lance-3B & .300 & .494 & .356 & .256 & .261 & .228 \\
LoomVideo & .593 & .477 & .232 & .147 & .243 & .232 \\
LTX-2.5 & .100 & \textbf{.733} & \textbf{.483} & \textbf{.375} & \textbf{.458} & \textbf{.408} \\
Phantom-Wan-1.3B & .583 & .471 & .338 & .254 & .217 & .233 \\
SANA-Streaming & .267 & .467 & .325 & .183 & .242 & .233 \\
SANA-Video2B & .033 & .467 & .325 & .233 & .242 & .250 \\
Wan2.1-VACE-1.3B & \textbf{.733} & .528 & .269 & .253 & .250 & .247 \\
\midrule
Human sample & .828 & .450 & .237 & .251 & .223 & .192 \\
Judge, same units & .428 & .425 & .271 & .235 & .283 & .217 \\
\midrule
Nothing happens & 1.000 & .503 & .500 & .250 & .250 & .250 \\
\bottomrule
\end{tabular}
\end{table}

\begin{table}[!ht]
  \caption{Success Rate and second reading by task, from the judge on all item--model units of the laws whose
  requested end differs from the start (all but Identity and Inverse). Units: item--model units. Second reading:
  share of units in which every final answer is right and Scene Fidelity is at least 3 of 5.}
  \label{tab:second_reading}
  \centering
  \small
\begin{tabular}{@{}lrrr@{}}
\toprule
Task & Units & Success & Second reading \\
\midrule
T2V & 840 & .092 & .254 \\
SRVG & 360 & .064 & .200 \\
MRVG & 480 & .033 & .073 \\
TVE & 600 & .000 & .203 \\
RVE & 360 & .000 & .289 \\
TAE & 600 & .023 & .102 \\
\midrule
Generation & 1,680 & .069 & .190 \\
Editing & 1,560 & .009 & .184 \\
\bottomrule
\end{tabular}
\end{table}

\begin{table*}[!t]
  \caption{Law Adherence of a video in which nothing happens, and the judge's answers on the units in which it sees
  every requested step, by law. Law, nothing happens: the score of such a video by our scoring rules, over all 1,080
  records. Units with every step seen: share of the law's item--model units in which the judge sees every requested
  step; Law holds on them: share of these units in which the law holds. A equals B: share of pairs whose two paths
  give the same final answers on the attributes that the law constrains, over all pairs and over the pairs with
  every step seen. Intervals: 95\% item bootstrap. Human: number of the 228 human-check units (38 per law) in which
  every step is seen by the reference label / by the judge / by both.}
  \label{tab:law_floor}
  \centering
  \footnotesize
\begin{tabular}{@{}lrrrrr@{}}
\toprule
 & \lawmark{lawidempotence}\,Idem. & \lawmark{lawinverse}\,Inv. & \lawmark{lawlww}\,LWW & \lawmark{lawcomm}\,Comm. & \lawmark{lawnoncomm}\,N-comm. \\
\midrule
Law, nothing happens & .503 & .500 & .250 & .250 & .250 \\
Units with every step seen, \% & 20.7 & 4.0 & 3.8 & 4.7 & 3.6 \\
Law holds on them, \% & 58.3 (49.4--67.3) & 68.8 (48.3--83.9) & 67.7 (48.3--83.9) & 21.1 (7.9--37.1) & 24.1 (10.3--40.0) \\
A equals B, all pairs, \% & -- & -- & -- & 54.9 (50.7--59.0) & 60.3 (56.0--64.4) \\
A equals B, every step seen, \% & -- & -- & -- & 73.7 (59.0--86.1) & 34.5 (16.1--54.8) \\
\midrule
Human: every step seen / judge / both & 6 / 9 / 4 & 0 / 1 / 0 & 3 / 1 / 0 & 0 / 2 / 0 & 2 / 2 / 1 \\
\bottomrule
\end{tabular}
\end{table*}

\textbf{Law Adherence against doing nothing.} \Cref{tab:law_floor} gives the Law score of a video in which nothing
happens, the floor against which the Law scores of the main paper are read. We compute it from our scoring rules on
all 1,080 records: every state keeps its start value, no event is seen, and the order question finds neither step. It is 0.50 on Idempotence and Inverse, where the start state holds and one Law
question fails (the end state on Idempotence, the order on Inverse), and 0.25 on the other three laws; on Identity,
doing nothing is the right output. One item, RVE-Idempotence-27, shows its change from the first frame by design, so
doing nothing earns 1.0 there and the Idempotence mean is 0.503. The judge gives these values to real videos too: on
our 20 control videos that do nothing outside Identity (15 unedited sources and 5 frozen first frames) it gives exactly
this score 17 times and a lower one 3 times, and on the 10 real clips and constructed passes it gives the full score
9 times. The table also restricts the judge's answers to the units in which it sees every requested step. There the law
holds in 58 to 69\% of the single-path units, and the two paths of a pair end alike in 74\% of Commutativity pairs
against 34\% of Non-commutativity pairs (Fisher's exact test, $p=0.003$), the direction that the laws ask for. These
units are few (4 to 21\% per law), and about half of the pairs are T2V. The human labels cannot check them: of the 190
sampled units outside Identity, the reference label sees every step on 11, the judge on 15 and both on 5. The judge's
event questions find only 0.62 of the steps that the raters see and are human-primary (\cref{tab:supp_gate}), so we
report this view as the judge's reading, not as an established result.

\textbf{Where the chain breaks.} A two-step path has two separate step questions and an order question; this covers
nearly all paths of Inverse, Last-write-wins, Commutativity and Non-commutativity, while Idempotence has one step
question and Identity none. Over 4,817 paths, the order fails first in 0.6\% and the final state in 0.6\%. On the
227 sampled two-step paths, weighted, the human labels give the start state 64.9\%, the first step 28.7\%, the second
step 3.6\%, the order 0.0\% and the final state 0.5\%, with 2.1\% passing the chain; the judge gives 61.1, 29.4, 4.9,
0.3, 0.4 and 3.9\% on the same paths. On the human labels, TAE also has the smallest share of start-state failures,
52.0\%, and 42.4\% fail first at the first step. We expected the second step to be harder than the first. The data
do not support this: on paired paths the rate of step one minus step two is $-0.010$ (95\% interval $-0.023$ to
$0.003$), and with Holm correction over the six tasks only SRVG differs ($-0.085$), where the second step does
better; RVE leans the other way ($+0.034$, $p=0.028$ before correction). Order
questions rarely get the chance to fail on their own. Of 1,577 matched pairs in Commutativity and Non-commutativity,
both paths show the right order in 4.8\%, the judge names the same first step for both paths in 12.6\%, and in
81.1\% at least one path does not show both steps. We also expected a shortcut in Last-write-wins, where a model
would show only the last write. The first write is seen more often than the last (0.199 against 0.161).

\textbf{Operations, references and prompt length.} On the first path of each item, the judge sees a whole-frame edit
in 3.2\% of cases, a colour or material change in 8.5\% and a shape change in 14.3\%; every other kind lies between
21\% and 27\%. Of the 1,080 items, 878 are never solved by any open model. To check how reliable these operation kinds are, an author
tagged a seeded random sample of 100 operations blind, from the written rules alone, with all 28 operations of the 14 hard cases included. Agreement with
the tags is 66 of 100 (Cohen's $\kappa=0.58$) and 12 of 28 on the hard cases. Most differences lie between placing an
object and bringing in a new one, and between moving an object and starting or stopping a process, so we read these
kinds as a coarse grouping. Shape change rests on only 133 cases, so its rate is the least certain. More references
do not lower the rate of reference questions answered as expected: it is 0.590 with two references and 0.616 with
three on MRVG, and all three models that run both SRVG and MRVG answer more reference questions as expected on MRVG. Prompt length is not the cause
either. The longest prompt has 244 T5 tokens and about 215 Gemma tokens, below every limit stated in the official
code (300 to 4,096), so no prompt is cut. Within a task, the rank correlation of length with Overall lies between
$-0.24$ (TAE) and $0.00$ (TVE).

\textbf{Static edits.} \Cref{tab:second_reading} gives the Success Rate and the second reading of
\cref{sec:results_static} of the main paper by task. Among paths with every final answer right, the judge sees no requested event in 88.7\% for TVE
and 69.3\% for RVE. On the human sample, 14 of the 72 editing units pass the second reading, a weighted rate of
0.210 (0.113 to 0.314; judge 0.222); of the 11 generation units that pass it, out of 80, 1 is static. Pixel measures
add a separate view. On TVE and TAE Identity, where the right output is the source itself, the median
SSIM~\cite{wang2004ssim} against the source lies between 0.74 and 0.89 for most model--task pairs, with two
exceptions. Bernini-R-1.3B reaches 0.957 on TVE and falls to 0.529 on TAE, where it uses its official motion-change
route: we and an agent looked at frames of two items, and in both the scene stays and the motion is drawn again. Over these 300 outputs, SSIM and the
judge's Scene Fidelity are not correlated ($r=0.04$), because they measure different things: a video can keep every
stated element and still differ pixel by pixel.

\textbf{Ablations.} The four changes are two new seeds; the first step alone; the same two steps in plain time words
(``In the first half of the video, \ldots{} In the second half of the video, \ldots''); and, for the three editors, a
second call that applies the second step to the output of the first-step call. The items were drawn blind to
results. The 1,538 calls are 672 seed calls (336 paths, two seeds), 294 first-step calls, 294 temporal calls, 182
chained calls and 96 repeats of LTX-2.5 seed-0 calls on our main GPU. Table~\hyperref[tab:ablations]{5} of the main paper counts the
paths that each test can read: it leaves out the 5 first steps that change nothing by design; for step seen after
Step~1, 2 more calls of one path whose first step alone no longer names the object its step question asks about; the 26
Inverse paths of the chained test, where an unchanged video would pass; and, for start and final, the 42 Inverse paths or
paths with no changed element. All calls and the seed~0 videos of the same paths were judged on one GPU allocation, where the seed~0
answers equal the answers of the main results on all 240 paths. Repeating the LTX-2.5 calls on our main GPU moves its rate of
paths with all final answers right by $-0.052$ ($-0.144$ to $0.042$). We test only pooled differences; \cref{sec:supp_ablations}
gives each model. Asked for the first step alone, models get its
end state right in 0.529 against 0.412 of paths, and the step itself is seen more often too ($+0.049$, $0.011$ to
$0.087$). Of the 153 paths that get the end state right alone, 103 keep the step in the original call (the step is
seen or its end state holds), 30 are static even alone (the end state is there, the event is not), and only 20 lose
it; most of the 20 come from LTX-2.5 (12) and most static cases from JoyAI-Video-Edit (16). The second step leaks into 7 of the 247 first-step
videos that should not show it. With plain time words, the step is seen about as often (0.197 against 0.184), and
start and final are both right in 0.171 against 0.135, not significantly after Holm correction ($p=0.056$). The
chained second call raises the second reading from 0.301 to 0.353 ($p=0.33$ after Holm correction); when the first
call's end state is right, the second reading is right in 36 of 58 paths, otherwise in 19 of 98. Splitting the instruction into two calls helps a model that does
each step well, and errors of the first call carry over. Scored strictly, with the start state and the first step
taken from the first call and the second step and the final state from the chained call, no unit passes in either
form (0 of 128 chained and 0 of 128 single calls), and Law Adherence is 0.264 against 0.260. We and an agent looked at frame sheets of a seeded 400 ablation outputs
and found no technical defect. Our calls use no prompt enhancer, so we also ran the six official enhancers we could
find on the 84 T2V paths of the draw, as text only, with no video, to see whether they keep both steps in the asked
order. They are the full recipe of LTX-2.5, the local default of
Wan2.1-VACE-1.3B and Phantom-Wan-1.3B (their pinned code runs neither on our tasks: Wan2.1's fails on VACE tasks,
and Phantom's runs only in its T2V branch, a task we do not run it on), and the templates of Bernini-R-1.3B, Lance-3B and Cosmos3-Edge. These last
three name a paid outside endpoint, so we sent their templates to the same local Qwen2.5-14B, and their numbers
describe the template on that model, not the product. An agent read all 504 outputs and we checked its reading: 484
keep both steps in the asked order. Five enhancers do so on 81 to 84 of the 84 paths. LTX-2.5 does so on 70, because
13 of its outputs write the two steps as simultaneous. T2V enhancers take text alone, so this says nothing about
editing. \Cref{sec:supp_d328} runs three of these enhancers inside generation.

\textbf{Further limitations.} The disputed answers of the human check were hard enough that each rater changed about
half on a second look. Three of the six enhancers ran as templates on a local stand-in model. The judge records the
chosen answer of each question, not its probability. SANA-Video2B keeps the motion score of its official usage, also
on Identity. Four RVE sources come from a fixed camera, where a repeated edited frame can pass, and one RVE item asks
for a size relative to a panel that only the next step adds. We evaluate one closed model, on 72 items and at one seed
(\cref{sec:supp_closed}), and the sources are public stock media, which some models may have seen
in training.

\section{Ablations by Model}
\label{sec:supp_ablations}

\Cref{tab:supp_ablation_models} breaks the pooled differences of \cref{sec:results_ablations} down by model. We test
only the pooled differences, so these intervals describe each model and are not tests. Asking for the first step
alone helps JoyAI-Video-Edit ($+0.195$, $0.099$ to $0.301$) and LoomVideo ($+0.159$, $0.029$ to $0.290$) most, and
SANA-Streaming little, as it misses the step alone in 49 of 54 paths. Plain time words change the end state of no
model clearly; for LTX-2.5 they raise start and final both right by $+0.125$ ($0.028$ to $0.225$). The chained
second call helps only JoyAI-Video-Edit ($+0.167$, $0.029$ to $0.300$); LTX-2.5 is a generator and has no chained
call.

\begin{table*}[!t]
  \caption{Ablations by model: rate with the change minus rate of the seed~0 call on the same paths,
  with 95\% item-clustered bootstrap intervals; judge answers only. Step~1: the first step alone; end state: the
  first step's end state is right; step seen: the judge sees the first step. Temporal: plain time words; end
  state: every final answer is right; step seen: every step is seen; start+final: start and final state are both
  right. Chain: a second call on the first call's output; 2nd reading: every final answer is right and Scene
  Fidelity is at least 3 of 5. --: LTX-2.5 is a generator and has no chained call.}
  \label{tab:supp_ablation_models}
  \centering
  \footnotesize
\begin{tabular}{@{}lllll@{}}
\toprule
Change, outcome & JoyAI-Video-Edit & LoomVideo & LTX-2.5 & SANA-Streaming \\
\midrule
Step 1, end state & +.195 (+.099, +.301) & +.159 (+.029, +.290) & +.071 ($-$.037, +.181) & +.018 ($-$.039, +.088) \\
Step 1, step seen & +.037 ($-$.025, +.103) & +.059 ($-$.030, +.149) & +.083 ($-$.013, +.185) & .000 (.000, .000) \\
Temporal, end state & $-$.059 ($-$.172, +.046) & $-$.057 ($-$.174, +.061) & +.059 ($-$.035, +.152) & $-$.018 ($-$.082, +.038) \\
Temporal, step seen & +.012 (.000, +.038) & +.014 (.000, +.045) & +.036 ($-$.072, +.141) & $-$.018 ($-$.058, .000) \\
Temporal, start+final & $-$.028 ($-$.071, .000) & +.033 ($-$.031, +.102) & +.125 (+.028, +.225) & .000 (.000, .000) \\
Chain, 2nd reading & +.167 (+.029, +.300) & $-$.083 ($-$.250, +.075) & -- & $-$.021 ($-$.065, .000) \\
\bottomrule
\end{tabular}
\end{table*}

\section{Closed Model}
\label{sec:supp_closed}

\textbf{Selection and run.} To see how a commercial system does on the same items, we run Gemini Omni 1.2
Flash~\cite{google2026geminiomni} (\texttt{gemini-omni-1.2-flash})
through the Gemini API on 72 items, two from each task--law cell; our budget covered only these 72 items. The items
come from a seeded random draw over the items outside the 36 used to develop the judge, fixed a week before the first
call. The prompts are those of the benchmark, unchanged. We send no thinking setting, and the API reports 198 to 2,164
thought tokens per call, which are encrypted, so we cannot read them. Generation asks for 1280$\times$720 at 16:9 and 5\,s, and the API returns
24\,fps. For edits (TVE, RVE, TAE) the API refuses a duration or an aspect ratio, so an edit keeps the size and length
of its source. We send seed~0, but the API does not document whether a seed fixes the output; two repeated calls gave
nearly the same video (mean absolute RGB difference 0.55 and 0.64 at 160$\times$90, against 1.05 to 132.77 between
two seeds of the open models). The outputs carry audio, which the judge does not use.

\begin{table*}[!t]
  \caption{Every model on the 72-item subset of the closed model (two items per task--law cell). Items: subset items
  of the tasks the model takes. Success, Law, Operation and Overall: the model's judge scores on these items.
  Gemini's Success counts its one item with no video as a failure; $^*$: over the 71 items with a video. Gemini
  Success: Gemini's Success on the same items as the row; Difference: Gemini's Success minus the model's, with a
  95\% item-bootstrap interval (2,000 draws).}
  \label{tab:supp_closed_models}
  \centering
  \footnotesize
\begin{tabular}{@{}lrccccccc@{}}
\toprule
Model & Items & Success & Law & Operation & Overall & Gemini Success & Difference & 95\% interval \\
\midrule
Gemini Omni 1.2 Flash & 72 & .444 & .616$^*$ & .711$^*$ & .652$^*$ & -- & -- & -- \\
\midrule
Bernini-R-1.3B & 72 & .125 & .347 & .316 & .304 & .444 & +.319 & +.208 to +.444 \\
LoomVideo & 60 & .083 & .338 & .208 & .231 & .400 & +.317 & +.183 to +.450 \\
JoyAI-Video-Edit & 36 & .083 & .285 & .243 & .235 & .194 & +.111 & +.028 to +.222 \\
Lance-3B & 36 & .028 & .271 & .250 & .234 & .444 & +.417 & +.278 to +.583 \\
Wan2.1-VACE-1.3B & 36 & .083 & .403 & .271 & .268 & .694 & +.611 & +.444 to +.778 \\
Phantom-Wan-1.3B & 24 & .125 & .406 & .302 & .309 & .625 & +.500 & +.292 to +.708 \\
SANA-Streaming & 24 & .000 & .219 & .135 & .151 & .250 & +.250 & +.083 to +.417 \\
Cosmos3-Edge & 12 & .000 & .229 & .188 & .167 & .833 & +.833 & +.583 to +1.000 \\
LTX-2.5 & 12 & .167 & .417 & .708 & .581 & .833 & +.667 & +.417 to +.917 \\
SANA-Video2B & 12 & .083 & .333 & .292 & .266 & .833 & +.750 & +.500 to +1.000 \\
\bottomrule
\end{tabular}
\end{table*}

\begin{table}[!t]
  \caption{Success by task on the closed-model subset: number of the 12 subset items of each task that the model
  passes, by the judge. By the raters: Gemini's passes by the raters' agreed label. --: the model does not take the
  task. Gemini's item with no video is a TVE item and counts as a failure.}
  \label{tab:supp_closed_tasks}
  \centering
  \footnotesize
  \setlength{\tabcolsep}{4pt}
\begin{tabular}{@{}lcccccc@{}}
\toprule
Model & T2V & SRVG & MRVG & TVE & RVE & TAE \\
\midrule
Gemini Omni 1.2 Flash & 10 & 8 & 7 & 2 & 1 & 4 \\
\quad by the raters & 8 & 9 & 6 & 2 & 1 & 4 \\
\midrule
Bernini-R-1.3B & 2 & 2 & 2 & 1 & 2 & 0 \\
LoomVideo & 0 & -- & 2 & 2 & 1 & 0 \\
JoyAI-Video-Edit & -- & -- & -- & 2 & 1 & 0 \\
Lance-3B & 1 & -- & -- & 0 & -- & 0 \\
Wan2.1-VACE-1.3B & 1 & 2 & 0 & -- & -- & -- \\
Phantom-Wan-1.3B & -- & 2 & 1 & -- & -- & -- \\
SANA-Streaming & -- & -- & -- & 0 & -- & 0 \\
Cosmos3-Edge & 0 & -- & -- & -- & -- & -- \\
LTX-2.5 & 2 & -- & -- & -- & -- & -- \\
SANA-Video2B & 1 & -- & -- & -- & -- & -- \\
\bottomrule
\end{tabular}
\end{table}

\textbf{Coverage.} 94 of the 96 paths returned a video. Both paths of TVE-Commutativity-27 failed in all five
attempts (three for Path~A, two for Path~B) with a generic invalid-argument error and no reason; no call was refused by a safety filter. That item
counts as a failure for Success, and the other scores use the 71 items with a video. Both paths of
T2V-NonCommutativity-05 contain a camera cut; we keep them as returned.

\textbf{Judging.} The judge runs in the condition of record. Before judging these outputs, we ran 270 judge calls of
record again on the same GPU allocation, and every answer was identical. The open-model numbers below are the scores of
record restricted to the subset items.

\textbf{Results.} \Cref{tab:supp_closed_models} gives every model on the subset items it covers, with Gemini's Success
on exactly those items. Gemini's Success is higher than that of every open model on the items they share. The
smallest gap is against JoyAI-Video-Edit, which takes only the editing tasks: Gemini passes 4 of its 36 items that
JoyAI fails and none the other way (exact McNemar $p=0.125$). \Cref{tab:supp_closed_tasks} gives Success by task: the
gain is largest in generation, and in TVE and RVE Gemini passes no more items than the best open model. By law, it
passes 7 of 12 Identity items, 6 of 12 for each of Idempotence, Inverse, Commutativity and Last-write-wins, and 1 of
12 Non-commutativity items. Scaled to 854$\times$480 and judged again, the same outputs pass 34 of 72 items (0.472),
so resolution does not explain the result.

\begin{table*}[!t]
  \caption{Official prompt enhancers inside generation (T2V): each model on the 84 paths (60 items) of the ablation
  draw, once with the benchmark prompt (off) and once with its enhancer's text (on), on one GPU and with seed~0;
  Cosmos3-Edge also on all 240 T2V paths (180 items). Text kept: enhanced texts that keep both steps in the asked
  order (the questions of \cref{sec:supp_results}); the 30 Identity paths have no steps, so the 240-path row counts
  210 texts. Success over items; start state: share of paths whose start-state questions are all answered as
  expected; first step: share of paths in which the judge sees the first step (paths without such questions are
  left out); each with exact McNemar $p$, uncorrected. Law and Operation: on minus off on
  the $[0,1]$ scale of the main paper, with 95\% item-bootstrap intervals (2,000 replicates). Judge answers only.}
  \label{tab:supp_d328_enhancers}
  \centering
  \footnotesize
  \setlength{\tabcolsep}{2.5pt}
\begin{tabular}{@{}lllllll@{}}
\toprule
Model & Text kept & Success, off / on ($p$) & Law, on$-$off & Operation, on$-$off & Start state, off / on ($p$) & First step, off / on ($p$) \\
\midrule
LTX-2.5 & 70/84 & .250 / .300 (.629) & +.050 ($-$.033, +.142) & +.037 ($-$.071, +.146) & .691 / .702 (1.000) & .595 / .679 (.230) \\
Wan2.1-VACE-1.3B & 74/84 & .000 / .017 (1.000) & +.021 ($-$.017, +.058) & +.058 ($-$.021, +.142) & .583 / .500 (.118) & .191 / .262 (.286) \\
Cosmos3-Edge & 69/84 & .017 / .100 (.125) & +.067 (+.004, +.129) & +.163 (+.062, +.275) & .429 / .464 (.720) & .155 / .298 (.036) \\
Cosmos3-Edge, all 240 paths & 171/210 & .044 / .172 ($<$.001) & +.124 (+.074, +.172) & +.218 (+.161, +.281) & .438 / .529 (.026) & .143 / .352 ($<$.001) \\
\bottomrule
\end{tabular}
\end{table*}

\begin{table*}[!t]
  \caption{14B models against their 1.3B versions on the same items, by task. S2: the 12 items of each task in the
  closed-model subset (\cref{sec:supp_closed}); S5: these and the next three items of each task--law cell in the same
  seeded order (30 items per task). The 1.3B numbers are the scores of the main results. Success: 1.3B / 14B over
  items, with exact McNemar $p$; Law and Operation: 14B minus 1.3B on the $[0,1]$ scale of the main paper, with 95\%
  item-bootstrap intervals (2,000 replicates). Gemini Success: the closed model on the same S2 items. Because of API
  cost, the closed-model run covers S2 only (\cref{sec:supp_closed}), so the Gemini cells of S5 stay empty (--). Judge answers
  only.}
  \label{tab:supp_d328_scale}
  \centering
  \footnotesize
  \setlength{\tabcolsep}{4pt}
\begin{tabular}{@{}llllll@{}}
\toprule
Model, task, subset & Items & Success, 1.3B / 14B ($p$) & Law, 14B$-$1.3B & Operation, 14B$-$1.3B & Gemini Success \\
\midrule
Wan2.1-VACE-14B, T2V, S2 & 12 & .083 / .167 (1.000) & $-$.083 ($-$.208, +.021) & +.042 ($-$.250, +.333) & .833 \\
Wan2.1-VACE-14B, SRVG, S2 & 12 & .167 / .250 (1.000) & +.062 ($-$.167, +.271) & +.167 ($-$.125, +.438) & .667 \\
Wan2.1-VACE-14B, MRVG, S2 & 12 & .000 / .167 (.500) & $-$.021 ($-$.250, +.229) & +.208 (.000, +.458) & .583 \\
Wan2.1-VACE-14B, T2V, S5 & 30 & .167 / .167 (1.000) & $-$.058 ($-$.167, +.042) & +.067 ($-$.092, +.233) & -- \\
Wan2.1-VACE-14B, SRVG, S5 & 30 & .133 / .133 (1.000) & $-$.058 ($-$.200, +.075) & +.092 ($-$.075, +.250) & -- \\
Wan2.1-VACE-14B, MRVG, S5 & 30 & .033 / .100 (.625) & $-$.083 ($-$.233, +.058) & +.067 ($-$.108, +.242) & -- \\
Phantom-Wan-14B, SRVG, S2 & 12 & .167 / .333 (.500) & +.104 ($-$.042, +.292) & .000 ($-$.292, +.292) & .667 \\
Phantom-Wan-14B, MRVG, S2 & 12 & .083 / .083 (1.000) & +.042 ($-$.042, +.146) & +.021 ($-$.104, +.146) & .583 \\
Phantom-Wan-14B, SRVG, S5 & 30 & .133 / .200 (.625) & +.050 ($-$.033, +.150) & .000 ($-$.167, +.167) & -- \\
Phantom-Wan-14B, MRVG, S5 & 30 & .167 / .100 (.500) & $-$.067 ($-$.183, +.033) & $-$.025 ($-$.133, +.075) & -- \\
\bottomrule
\end{tabular}
\end{table*}

\textbf{Whole-benchmark range.} The subset is a stratified random sample: two of the 29 items of each task--law cell
outside the 36 development items. We estimate Gemini's scores over all 1,044 such items with a stratified estimator
that groups the cells by task (12 sampled items of 174 per task), with a finite-population correction and 95\%
intervals: a Wilson interval on the design's effective sample size for Success and $t$ intervals for the other scores.
The ranges are 0.33 to 0.56 for Success, 0.54 to 0.69 for Law Adherence, 0.63 to 0.78 for Operation Accuracy and 0.58
to 0.71 for Overall. We checked the method on the open models, whose results on the whole benchmark we have. Over 1,000
fresh subsets drawn in the same way, the ranges contain a model's actual score in 98\% of draws for Success and in 96
to 97\% for the other scores, and the ranges from the actual subset contain it for all 40 model--score pairs. Grouping
by cell instead gives ranges that are too narrow (91 to 93\% for the graded scores): with two items, a cell whose two
items agree shows no spread. The ranges cover the choice of items only, not the seed or the judge's errors.

\textbf{What these numbers are.} They are judge readings. Gemini is not in the human sample of
\cref{sec:supp_human}, so we checked the judge on its outputs separately. Both raters, each alone, answered the
questions the judge answers for all 71 items with a video (94 paths); in one call they then settled the 64 answers on
which they differed and which could change the scoring. The judge's answers were not shown on the forms or in the
call. Before the call, the two raters gave the same Success verdict on 69 of the 71 items. Against the agreed label,
the judge gives the same Success verdict on 61 of the 71 items (0.86, 95\% interval 0.77 to 0.93; $\kappa=0.71$): it
passes 6 of the 41 items the raters fail and fails 4 of the 30 they pass. Over all 72 items the raters' Success is
0.417 (30 of 72), against 0.444 by the judge (\cref{tab:supp_closed_tasks}). The judge passes a unit the raters fail
more often here than on the open models (5 of 204 in the human sample). We make no pairwise claim.

\section{Prompt Enhancers and Model Size}
\label{sec:supp_d328}

This section checks whether two choices of the setup in \cref{sec:controlled_paths} of the main paper change the
results: three T2V models run with their official prompt enhancer switched on during generation, and two model
families run at 14B instead of 1.3B. All runs
use the generation settings of the main study and seed~0, and the tests were fixed before any output existed. The
judge runs in the condition of record. Before judging on each of the two GPU allocations used, we ran 270 judge calls
of record again there, and every answer was identical. The enhancer and 14B outputs are judge readings; no rater
checked them.

\textbf{Enhancers.} The main study runs every open model with its official prompt enhancer disabled. Here we ran
three T2V models with it on the 84 T2V paths of the ablation draw (\cref{sec:supp_results}): LTX-2.5 with its own
recipe (Gemma~4 E2B with the system prompt of its pinned code, greedy decoding); Wan2.1-VACE-1.3B with the English
prompt extension of the VACE authors' code (Qwen2.5-3B-Instruct with the Wan system prompt, one saved text per path),
because the extension in Wan2.1's own script fails on VACE tasks; and Cosmos3-Edge with its own reasoner (the
checkpoint served by vLLM with the framework's text-to-video templates). Cosmos3-Edge also ran on the other 156 T2V
paths, an extension fixed before any output existed. For each model, the videos without the enhancer were generated again on the same GPU as those with it.

\textbf{Enhanced texts.} An agent read every enhanced text with the questions of \cref{sec:supp_results}, and we
checked its reading. Both steps
stay in the asked order in 70 of 84 texts for LTX-2.5, 74 for Wan2.1-VACE-1.3B and 69 for Cosmos3-Edge, and in
171 of the 210 Cosmos3-Edge texts with two steps over all 240 paths. LTX-2.5 writes the two steps as simultaneous in 13 texts and loses or changes a step in 1; the VACE extension does
so in 5 and loses or changes a step in 5; the Cosmos3-Edge reasoner keeps the order but loses or changes a step in
15 of 84 texts. For Wan2.1-VACE-1.3B and Cosmos3-Edge these counts are lower than in \cref{sec:supp_results} (84 and
81), where other models wrote the texts: the VACE authors' extension instead of Wan2.1's own, and Cosmos3-Edge's
reasoner instead of its template on a stand-in model. The LTX-2.5 texts are the same in both checks.

\textbf{Effect on scores.} \Cref{tab:supp_d328_enhancers} gives the results. For LTX-2.5 and Wan2.1-VACE-1.3B, no
measure changes clearly: every interval includes zero and every $p$ is at least $0.118$. Cosmos3-Edge gains. On the
84 paths, Law rises by $0.067$ ($0.004$ to $0.129$) and Operation by $0.163$ ($0.062$ to $0.275$), the first step is
seen in $0.298$ against $0.155$ of paths ($p=0.036$), and Success ($0.017$ to $0.100$, $p=0.125$) does not change
clearly; over all 240 paths, Success rises from $0.044$ to $0.172$ ($p<0.001$), Law by $0.124$, Operation by $0.218$
and the start state from $0.438$ to $0.529$ ($p=0.026$). Its model card recommends rewritten prompts. With the enhancer off, the main
results measure each model on the benchmark prompt as written; with it on, a score also depends on the rewrite,
which loses or changes a step in 39 of the 210 Cosmos3-Edge texts.

\textbf{Repeatability.} Calling Wan2.1-VACE-1.3B again with the same code, inputs and seed reproduced the main output
byte for byte on all 23 paths whose main output was made on the same H100, and on none of the 61 paths made on a
slice of another H100. For Cosmos3-Edge, whose main outputs come from an L4 on another host, none of 5 repeats
matched. For LTX-2.5, whose main outputs also come from the L4, none of 3 repeats matched the seed-0 repeats of
\cref{sec:supp_results}, made on a slice of another H100. Its new videos without the enhancer cover the whole T2V task, and their scores stay close to those of the
main results: Success $0.044$ against $0.039$, Law $0.265$ against $0.261$, Operation $0.228$ against $0.226$.
This fits the main study's design, in which paired paths share the host and GPU slot
(\cref{sec:controlled_paths} of the main paper), and it is why the videos without the enhancer were generated again
here rather than taken from the main study.

\textbf{Model size.} For two families of the main study, Wan2.1-VACE and Phantom-Wan, the same code also runs a 14B
version. We ran Wan2.1-VACE-14B (T2V, SRVG, MRVG) and Phantom-Wan-14B (SRVG, MRVG) with the pinned code and the
generation settings of their 1.3B records on the items of the closed-model subset (S2) and on
three more items of each task--law cell (S5). Phantom-Wan-14B differs in two run conditions: it uses model offload,
the default of its official single-GPU command, and one changed line loads its weights on the CPU first, so that it
fits on one GPU. \Cref{tab:supp_d328_scale} compares each with its 1.3B version as scored in the main results; those
outputs come from the main study, not from this run, so a difference also includes any change of host or card. On S2
and on S5, no Success difference is significant (every $p$ is at least $0.5$) and every Law and Operation interval contains
zero. On every task they run, the 14B models stay below Gemini Omni 1.2 Flash on the S2 items, by the judge
(\cref{sec:supp_closed}): Success at most $0.333$ against $0.583$ to $0.833$. With 12 items per task in S2 and 30
in S5, only large differences can be detected.

\end{document}